\documentclass[10pt,twocolumn,letterpaper]{article}

\usepackage[pagenumbers]{cvpr} 

\def\ourmethod{FoDi\xspace}
\def\td{\textsuperscript{\textdagger}}

\renewcommand{\paragraph}[1]{\vspace{.5em}\noindent\textbf{#1.}}

\usepackage{multirow}

\usepackage{colortbl}  
\newcommand{\scaleplaque}[1]{%
  \multicolumn{12}{@{}>{\columncolor[HTML]{FFFFFF}[0pt][0pt]}c@{}}%
  {\rule[-0.7ex]{0pt}{3.0ex}\large\textit{#1}}}

\usepackage{tikz}

\usetikzlibrary{arrows.meta,calc}

\newcommand{\vaReg}{\fontfamily{phv}\fontseries{m}\fontshape{n}\selectfont}
\newcommand{\vaBold}{\fontfamily{phv}\fontseries{b}\fontshape{n}\selectfont}
\newcommand{\vaFbig}{\vaBold\fontsize{12}{14.6}\selectfont}     
\newcommand{\vaFstage}{\vaBold\fontsize{10.5}{12.6}\selectfont} 
\newcommand{\vaFmodel}{\vaBold\fontsize{9}{11}\selectfont}      
\newcommand{\vaFop}{\vaBold\fontsize{9}{11}\selectfont}         
\newcommand{\vaFmath}{\fontsize{9}{11}\selectfont}              
\newcommand{\vaFlab}{\vaBold\fontsize{7}{8.4}\selectfont}       
\newcommand{\vaFcap}{\vaReg\fontsize{7}{8.4}\selectfont}        
\newcommand{\vaFplq}{\vaBold\fontsize{7}{8.4}\selectfont}       
\newcommand{\vaFtok}{\fontfamily{lmtt}\fontseries{m}\fontsize{7}{8.4}\selectfont}   
\newcommand{\vaFtokB}{\fontfamily{lmtt}\fontseries{b}\fontsize{7}{8.4}\selectfont}
\newcommand{\vaFval}{\vaReg\fontsize{6}{7.2}\selectfont}        

\definecolor{vaAmber}{HTML}{FFB000}     
\definecolor{vaOrange}{HTML}{FE6100}    
\definecolor{vaMagenta}{HTML}{DC267F}   
\definecolor{vaPurple}{HTML}{785EF0}    
\definecolor{vaBlue}{HTML}{648FFF}      
\definecolor{vaInk}{HTML}{1B1A40}
\definecolor{vaGray}{HTML}{5C6274}

\newcommand{\vaDefTok}[3]{%
  \expandafter\def\csname vaTokWord#1\endcsname{#2}%
  \expandafter\def\csname vaTokW#1\endcsname{#3}}
\vaDefTok{1}{Look}{0.68}
\vaDefTok{2}{!}{0.32}
\vaDefTok{3}{A}{0.38}
\vaDefTok{4}{hedgehog}{1.21}
\vaDefTok{5}{in}{0.42}
\vaDefTok{6}{the}{0.55}
\vaDefTok{7}{grass}{0.88}
\vaDefTok{8}{!}{0.32}
\newcommand{\vaMaskW}{0.86}   
\newcommand{\vaTokGap}{0.06}

\tikzset{
  va data/.style={fill=white, draw=vaInk!28, line width=0.7pt, inner sep=0pt, outer sep=0pt},
  va tok/.style={inner sep=0pt, outer sep=0pt, minimum height=0.38cm,
                 font=\vaFtok, text=vaInk, text height=1.5ex, text depth=0.45ex,
                 fill=vaInk!7, draw=none},
  va w/.style={},                                                        
  va m/.style={fill=vaBlue!25, draw=vaBlue, line width=0.8pt, text=vaInk, font=\vaFtokB}, 
  va r/.style={fill=white, draw=vaBlue, line width=1pt, font=\vaFtokB},   
  va op/.style={fill=vaAmber!32, draw=vaAmber, line width=1.2pt, font=\vaFop, text=vaInk,
                inner sep=0pt, outer sep=0pt, text height=1.5ex, text depth=0.4ex},
  va lab/.style={font=\vaFlab, text=vaInk, inner sep=0pt, text height=1.5ex, text depth=0.4ex},
  va val/.style={font=\vaFval, text=vaInk, inner sep=0pt},
  va plaque/.style={font=\vaFplq, fill=white, draw=#1, text=#1, line width=0.9pt,
                    inner ysep=2.2pt, inner xsep=4.5pt, outer sep=0pt,
                    text height=1.5ex, text depth=0.3ex},
  va arrow/.style={-{Stealth[length=5.8pt,width=5.3pt]}, line width=1.35pt, draw=vaInk,
                   line cap=butt, line join=miter},
}

\newcommand{\vaStageY}{9.73}
\newcommand{\vaStage}[4]{%
  \node[circle, fill=vaInk, text=white, inner sep=0pt, minimum size=0.46cm,
        font=\vaFop] at ({#1+0.23},\vaStageY) {#3};
  \node[anchor=west, inner sep=0pt, font=\vaFstage, text=vaInk] (vaStageTitle) at ({#1+0.62},\vaStageY) {#4};
  \draw[vaInk!35, line width=0.6pt] ($(vaStageTitle.east)+(0.22,0)$) -- (#2,\vaStageY);}

\def\vaMaskState{m}
\newcommand{\vaRow}[4]{%
  \gdef\vaRowW{0}%
  \foreach \vaSt [count=\vaI] in {#4} {%
    \edef\vaTwd{\csname vaTokW\vaI\endcsname}%
    \ifx\vaSt\vaMaskState \edef\vaTwd{\vaMaskW}\fi
    \pgfmathparse{\vaRowW+\vaTwd+\vaTokGap}\xdef\vaRowW{\pgfmathresult}}%
  \pgfmathparse{#2-(\vaRowW-\vaTokGap)/2}\xdef\vaRowX{\pgfmathresult}%
  \foreach \vaSt [count=\vaI] in {#4} {%
    \edef\vaTw{\csname vaTokWord\vaI\endcsname}%
    \edef\vaTwd{\csname vaTokW\vaI\endcsname}%
    \ifx\vaSt\vaMaskState \def\vaTw{[MASK]}\edef\vaTwd{\vaMaskW}\fi
    \pgfmathparse{\vaRowX+\vaTwd/2}\edef\vaTx{\pgfmathresult}%
    \node[va tok, va \vaSt, minimum width=\vaTwd cm] (#1-\vaI) at (\vaTx,#3) {\vaTw};
    \pgfmathparse{\vaRowX+\vaTwd+\vaTokGap}\xdef\vaRowX{\pgfmathresult}}}

\newcommand{\vaBars}[3]{%
  \foreach \vaH [count=\vaI] in {#3}
    \fill[#1] ($(#2-\vaI.north)+(-0.10,0.08)$) rectangle ++(0.20,\vaH);
  \draw[vaInk!45, line width=0.5pt, line cap=butt]
    ($(#2-1.north west)+(0,0.08)$) -- ($(#2-8.north east)+(0,0.08)$);}

\providecommand{\vaAssetDir}{}   
\newcommand{\vaPhoto}[4]{%
  \node[inner sep=0pt, outer sep=0pt, anchor=south west] at (#2,#3)
    {\includegraphics[width=#4cm]{\vaAssetDir #1}};}

\newcommand{\vaModel}[6]{%
  \filldraw[fill=#1!#2, draw=#1, line width=1.6pt, line join=miter]
      ({#3+0.22},#4) -- ({#5-0.22},#4) -- (#5,{#4+0.22}) -- (#5,{#6-0.22})
      -- ({#5-0.22},#6) -- ({#3+0.22},#6) -- (#3,{#6-0.22}) -- (#3,{#4+0.22}) -- cycle;}

\newcommand{\vaCapTop}[6]{%
  \filldraw[fill=#1!#2, draw=#1, line width=1.6pt, line join=miter]
      (#3,#4) -- (#5,#4) -- (#5,{#6-0.22}) -- ({#5-0.22},#6) -- ({#3+0.22},#6) -- (#3,{#6-0.22}) -- cycle;}
\newcommand{\vaCapBottom}[6]{%
  \filldraw[fill=#1!#2, draw=#1, line width=1.6pt, line join=miter]
      ({#3+0.22},#4) -- ({#5-0.22},#4) -- (#5,{#4+0.22}) -- (#5,#6) -- (#3,#6) -- (#3,{#4+0.22}) -- cycle;}

\newcommand{\vaDie}[2]{%
  \filldraw[fill=white, draw=vaInk, line width=0.7pt, line join=miter] ({#1-0.12},{#2-0.12}) rectangle ({#1+0.12},{#2+0.12});
  \foreach \vaPx/\vaPy in {-0.06/-0.06, 0.06/-0.06, 0/0, -0.06/0.06, 0.06/0.06}
    \fill[vaInk] ({#1+\vaPx},{#2+\vaPy}) circle (0.022);}

\usetikzlibrary{fit}

\newcommand{\ccPad}{0.15}   
\newcommand{\ccGut}{0.20}   
\newcommand{\ccGap}{0.16}   

\newcommand{\ccBody}{\vaFcap\color{vaInk}%
  \parindent=0pt \parskip=0pt \frenchspacing \spaceskip=\fontdimen2\font\relax
  \rightskip=0pt plus 3em\relax \tolerance=2000 \emergencystretch=1em
  \hyphenpenalty=5000 \widowpenalty=0 \clubpenalty=0
  \lineskiplimit=-10pt \lineskip=0pt }

\makeatletter
\newdimen\cc@hlht \newdimen\cc@hldp \newdimen\cc@hlpad
\newcommand{\ccHL}[2]{\leavevmode\begingroup\def\cc@hlcol{#1}\cc@hlloop#2 \cc@hlend\endgroup}
\def\cc@hlloop#1 #2\cc@hlend{%
  \cc@hlword{#1}%
  \if\relax\detokenize{#2}\relax\expandafter\@gobble\else\expandafter\@firstofone\fi
  {\cc@hlspace\cc@hlloop#2\cc@hlend}}
\def\cc@hlword#1{\setbox\z@\hbox{#1}%
  \rlap{\kern-\cc@hlpad{\color{\cc@hlcol}\vrule height\cc@hlht depth\cc@hldp
        width\dimexpr\wd\z@+2\cc@hlpad\relax}}\box\z@}
\def\cc@hlspace{{\color{\cc@hlcol}\leaders\hrule height\cc@hlht depth\cc@hldp
  \hskip\ifdim\spaceskip=\z@ \fontdimen2\font plus \fontdimen3\font minus \fontdimen4\font
         \else\spaceskip\fi\relax}}
\makeatother
\newcommand{\ccS}[1]{\ccHL{vaBlue!30}{#1}}      
\newcommand{\ccF}[1]{\ccHL{vaMagenta!21}{#1}}   

\newcommand{\ccTag}[2]{\vrule height 7.2pt depth 2.52pt width 0pt
  \smash{\fboxsep=1.1pt\fboxrule=0.7pt\fcolorbox{#1}{#1!24}{\vaFlab\color{vaInk}%
    \vrule height 5.4pt depth 1.6pt width 0pt\kern 1.2pt #2\kern 1.2pt}}%
  \vadjust{\kern 1.4pt}\hskip 0.55em\relax}

\newcommand{\ccItem}{\par\hangindent=0.75em\hangafter=1\noindent\makebox[0.75em][l]{\textbullet}}
\newcommand{\ccStd}[4]{\parbox[t]{#1}{\ccBody
  \hangindent=#2\relax\hangafter=-#3\relax\noindent
  \ccTag{vaBlue}{Uniform Masking:}#4\par}}
\newcommand{\ccFodi}[2]{\parbox[t]{#1}{\ccBody
  \noindent\ccTag{vaMagenta}{\ourmethod (ours):}#2\par}}

\tikzset{
  cc card/.style={draw=vaInk!28, line width=0.7pt, outer sep=0pt},
  cc rule/.style={draw=vaInk!20, line width=0.6pt},
  cc img/.style={draw=vaInk!28, line width=0.5pt, inner sep=0pt, anchor=north west},
  cc txt/.style={inner sep=0pt, anchor=north west},
}

\newcommand{\ccCard}[7]{%
  \node[cc img] (#1-img) at (\ccPad,-\ccPad) {\includegraphics[width=#4cm]{\vaAssetDir #3}};
  \node[cc txt] (#1-std) at (\ccPad,-\ccPad)
    {\ccStd{\dimexpr#2cm-\ccPad cm-\ccGut cm\relax}{\dimexpr#4cm+0.24cm\relax}{#5}{#6}};
  \node[cc txt] (#1-fodi) at ({#2+\ccGut},-\ccPad)
    {\ccFodi{\dimexpr20cm-\ccPad cm-\ccGut cm-#2cm\relax}{#7}};
  \coordinate (#1-tl) at (\ccPad,-\ccPad);
  \coordinate (#1-tr) at ({20-\ccPad},-\ccPad);
  \node[cc card, inner sep=\ccPad cm, fit=(#1-tl)(#1-tr)(#1-img)(#1-std)(#1-fodi)] (#1) {};
  \draw[cc rule] ($(#1.north west)+(#2,-\ccPad)$) -- ($(#1.south west)+(#2,\ccPad)$);
}

\definecolor{cvprblue}{rgb}{0.21,0.49,0.74}
\usepackage[pagebackref,breaklinks,colorlinks,allcolors=cvprblue]{hyperref}

\def\confName{CVPR}
\def\confYear{2027}

\title{Focused Diffusion: Improving Diffusion Vision-Language Models through Modality-Aware Masking}

\author{Alexander Agroskin \qquad Hilde Kühne \\
University of Tübingen, Tübingen AI Center\\
{\tt\small alexander.agroskin@uni-tuebingen.de}
}

\begin{document}
\maketitle
\begin{abstract}
Discrete diffusion vision-language models (VLMs) have recently shown strong potential in vision-language understanding. 
However, during training, diffusion models receive a loss signal only for masked tokens, leading to a drop in efficiency compared to autoregressive training.
This loss sparsity is exacerbated by the general sparsity inherent to multimodal data, where many tokens do not require multimodal information and so contribute little to cross-modal alignment.
To strengthen the training signal, we propose \textbf{Fo}cused \textbf{Di}ffusion (\ourmethod), an approach that shifts the masking during training towards multimodally important tokens.
Using the priors of autoregressive multimodal models, we score every token in the training corpus and increase the masking probability for those with higher scores.
We use the proposed method to convert various autoregressive VLMs into discrete diffusion VLMs and evaluate the resulting models on a variety of vision-language benchmarks. 
The results show that models converted with \ourmethod consistently outperform discrete diffusion VLMs trained with uniform masking across different inference budgets, resulting in new state-of-the-art diffusion VLMs at the 4B and 8B scales.
In addition, we score the tokens of scene graph datasets with a specialized autoregressive model and fine-tune with \ourmethod, which yields more performant specialized models than conventionally trained baselines.
We publish the training code and model checkpoints at \href{https://avagr.github.io/focused-diffusion/}{avagr.github.io/focused-diffusion}.

\end{abstract}
    
\section{Introduction}\label{sec:intro}

\begin{figure}[t]
  \centering
  \resizebox{0.88\columnwidth}{!}{
%
%
\begin{tikzpicture}[x=1cm, y=1cm]

\node[va data, minimum width=3.4cm, minimum height=3.60cm] (sample) at (1.70,1.80) {};
\node[va lab, anchor=west] at (0.19,3.39) {Training Sample};
\vaPhoto{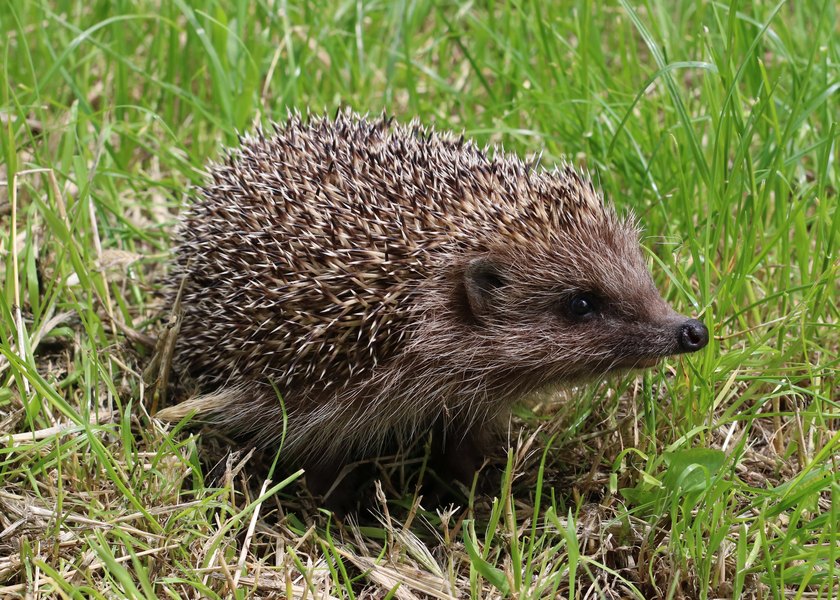}{0.15}{0.966}{3.10}
\node[font=\vaFcap, text=vaInk, inner sep=0pt, align=center] at (1.70,0.48)
  {\textquotedblleft Look! A hedgehog\\in the grass!\textquotedblright};

\vaModel{vaBlue}{22}{4.00}{0}{9.50}{1.00}
\node[font=\vaFmodel, text=vaInk, inner sep=0pt] at (6.75,0.50) {Autoregressive Teacher};
\node[va plaque=vaBlue] (frozen) at (8.45,1.00) {\hspace{8pt}Frozen};
\foreach \vaA in {90,30,150}
  \draw[vaBlue, line width=0.7pt, line cap=round]
    ($(frozen.west)+(0.25,0)+(\vaA:0.08)$) -- ($(frozen.west)+(0.25,0)+(\vaA+180:0.08)$);

\node[va data, minimum width=5.5cm, minimum height=2.10cm] (score) at (6.75,2.55) {};
\node[va lab, anchor=west] at (4.19,3.39) {Visual Importance};
\vaRow{s}{6.75}{1.84}{w,w,w,w,w,w,w,w}
\vaBars{vaOrange}{s}{0.15,0,0.0375,0.90,0.1125,0.0375,0.525,0}

\fill[white] (0,4.10) rectangle (9.5,5.59);
\fill[vaAmber!32] (0,5.05) rectangle (9.5,5.59);
\draw[vaAmber, line width=1.2pt, line join=miter] (0,4.10) rectangle (9.5,5.59);
\node[font=\vaFop, text=vaInk, inner sep=0pt] at (4.75,5.32) {Token Reweighing};
\foreach \vaH [count=\vaI] in {0.225,0.225,0.225,0.225,0.225,0.225,0.225,0.225}
  \fill[vaBlue] ({1.38+(\vaI-1)*0.36},4.27) rectangle ++(0.20,\vaH);
\foreach \vaH [count=\vaI] in {0.186,0.103,0.124,0.600,0.166,0.124,0.393,0.103}
  \fill[vaBlue] ({5.40+(\vaI-1)*0.36},4.27) rectangle ++(0.20,\vaH);
\draw[vaInk!45, line width=0.5pt, line cap=butt] (1.30,4.27) -- (4.18,4.27) (5.32,4.27) -- (8.20,4.27);
\draw[-{Stealth[length=4.4pt,width=4.2pt]}, vaInk, line width=1.0pt] (4.40,4.50) -- (5.10,4.50);

\node[va op, minimum width=7.2cm, minimum height=0.60cm] (fm) at (4.75,6.39) {};
\vaDie{3.36}{6.425}
\node[font=\vaFop, text=vaInk, inner sep=0pt] at (4.95,6.39) {Focused Masking};

\node[va data, minimum width=7.0cm, minimum height=1.50cm] (inp) at (4.75,7.94) {};
\node[va lab, anchor=west] at (1.44,8.48) {Multimodal Input};
\vaPhoto{fig/hedgehog.jpg}{1.40}{7.34}{1.26}
\vaRow{i}{5.48}{7.79}{w,w,w,m,m,w,m,w}

\vaModel{vaMagenta}{10}{1.25}{9.19}{8.25}{10.69}
\node[font=\vaFbig, text=vaInk, inner sep=0pt, align=center] at (4.75,9.94) {Discrete Diffusion\\Vision-Language Model};
\node[va plaque=vaMagenta] (training) at (6.95,10.69) {\hspace{8pt}Training};
\fill[vaMagenta] ($(training.west)+(0.25,-0.085)$)
  .. controls +(-0.085,0) and +(-0.03,-0.06) .. ++(-0.055,0.105)
  .. controls +(0.035,-0.02) and +(-0.01,-0.05) .. ++(0.065,0.075)
  .. controls +(0.005,-0.06) and +(0.075,0) .. cycle;

\node[va data, minimum width=5.5cm, minimum height=1.05cm] (recon) at (4.75,11.715) {};
\node[va lab, anchor=west] at (2.19,12.03) {Reconstructed Tokens};
\vaRow{o}{4.75}{11.53}{w,w,w,r,r,w,r,w}

\draw[va arrow] (3.40,0.50) -- (4.00,0.50);
\draw[va arrow] (6.75,1.00) -- (score.south);
\draw[va arrow] (sample.north) -- (1.70,4.10);
\draw[va arrow] (score.north) -- (6.75,4.10);
\draw[va arrow] (4.75,5.59) -- (fm.south);
\draw[va arrow] (fm.north) -- (inp.south);
\draw[va arrow] (inp.north) -- (4.75,9.19);
\draw[va arrow] (4.75,10.69) -- (recon.south);

\draw[va arrow, {Stealth[length=5.8pt,width=5.3pt]}-{Stealth[length=5.8pt,width=5.3pt]}]
  (8.25,7.79) -- (8.85,7.79) -- (8.85,11.53) -- (7.50,11.53);
\node[text=vaMagenta, inner sep=0pt, anchor=west, font=\fontsize{12}{14.6}\selectfont] at (9.02,9.94)
  {\mbox{\boldmath$\mathcal{L}$}};

\end{tikzpicture}}
  \caption{A brief overview of \textbf{\ourmethod}, our proposed method for modality-aware masking.}\label{fig:teaser}
\end{figure}
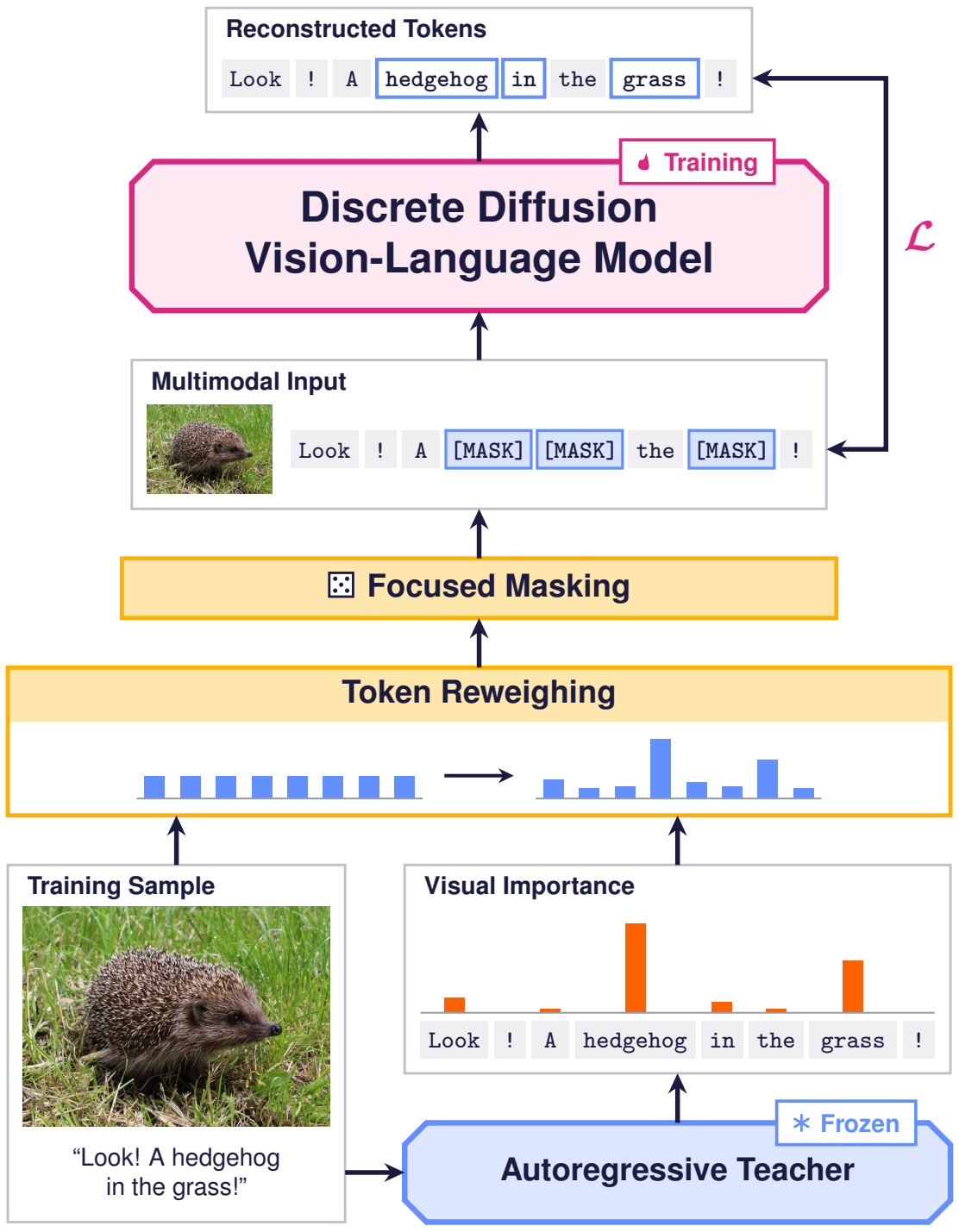

Vision-language models (VLMs)~\cite{liu2023visual,liu2024improved, bai2025qwen3, clark2026molmo2} have become capable general-purpose tools for visual understanding tasks.
Current architectures predominantly rely on autoregressive large language models (AR LLMs) as text decoders and thus generate their responses one token at a time~\cite{vaswani2017attention}.
While this paradigm is well aligned with the sequential nature of natural language, it forces the model to dedicate the same amount of computation to every token regardless of its informativeness~\cite{lin2024not, li2023compressing}, making long-form outputs slow to produce.
Discrete diffusion language models~\cite{austin2021structured, shi2024simplified, campbell2022continuous, sun2023scorebased} offer an alternative that addresses this limitation: starting from a fully masked response, they iteratively unmask it and generate a variable number of tokens per forward pass based on the model's confidence, which allows for a more flexible allocation of compute and for trading off quality against speed at inference time~\cite{cheng2026sdar, zhu2026llada}.

While recent diffusion language models have shown the potential to compete with AR models of a similar size~\cite{ye2025dream7bdiffusionlarge, bie2025llada2}, their scaling behavior has been found to lag behind that of AR training~\cite{von2026scaling, sahoo2026scaling}.
This scaling inefficiency can be attributed to the sparsity of the typical diffusion loss: at every training step, the model reconstructs only a subset of the input tokens, whereas teacher forcing~\cite{williams1989learning} in AR LLMs provides a training signal for every token in the sequence.
Moreover, the masked subset is typically chosen uniformly at random, without any regard for the informativeness of the selected tokens~\cite{parashar2026learnabilityinformed}.

In multimodal applications, this loss sparsity is exacerbated by the imbalance within most vision-language training samples -- the majority of tokens in a typical image description depend significantly more on the language context than on the visual input~\cite{huang2026spotlight, ye2026not}.
A sparse loss is therefore less likely to promote the reconstruction of multimodally critical tokens at training time, which further degrades the downstream multimodal performance.
An additional side effect of this modality imbalance is the tendency of VLMs to hallucinate, prioritizing the generation of plausible text over visual faithfulness~\cite{hallucinations2025interpreting, hsieh2023sugarcrepe, liu2024paying, ye2026not}.

Motivated by these challenges, we introduce \textbf{Fo}cused \textbf{Di}ffusion (\emph{\ourmethod}), a framework for training discrete diffusion VLMs that shifts the masking probabilities towards multimodally informative tokens.
Namely, we use a pretrained AR VLM as the source of visual importance by contrasting its token perplexities under clean and corrupted visual inputs.
We increase the masking probability of the tokens proportionately to the difference between these perplexities, so that visually important tokens with a lower perplexity are masked more often.
We demonstrate that this framework serves as an effective source of token importance for discrete diffusion VLM training.
A brief overview of our approach can be seen in \Cref{fig:teaser}.

Beyond that, our method combines especially well with another common approach to alleviating the training inefficiency of discrete diffusion models: initialization from an AR model, which has been shown to be a data- and compute-efficient way of obtaining performant block diffusion VLMs~\cite{wu2026fast, zeng2026diffusionvl}.
Since the AR model is already available, it can also serve as the source of visual importance without requiring an external scoring model, and as the diffusion model inherits its weights, its scores are likely to be intrinsically aligned with the subsequent training.

To evaluate the proposed approach, we apply \ourmethod to the Molmo2~\cite{clark2026molmo2} model family. Using Focused Diffusion at training time, we obtain new state-of-the-art diffusion VLMs at the 4B and 8B scales, which consistently outperform models trained with an order of magnitude more data and compute.
The improvements are especially pronounced on captioning, where our models produce more detailed and better grounded descriptions.
Moreover, our evaluation indicates that the benefits of focused masking extend beyond single-token decoding. When multiple tokens are committed per forward pass, \ourmethod maintains the captioning performance longer, while state-of-the-art models and our baseline trained with uniform masking degrade faster.

We further show that, while the method relies on an AR teacher for importance sampling, \ourmethod does not shift the model towards autoregressive decoding patterns, as measured by its local and global autoregressive-ness. 
Finally, we demonstrate that focused masking generalizes beyond AR-to-diffusion conversion and even works in the case of fine-tuning pretrained diffusion VLMs. 
To this end, we apply \ourmethod while fine-tuning our model as well as the SDAR-VL~\cite{cheng2026sdar} model, a diffusion VLM that was not adapted from an AR model, on scene graph generation.
As the teacher, we leverage a specialized external model to generate the token importance scores, improving the validity and the relation recall of the predicted scene graphs. 
This shows that the method has high flexibility in selecting a suitable model for computing token importance scores.

Our main contributions can be summarized as follows:
\begin{itemize}
    \item We propose \ourmethod, a training framework for discrete diffusion VLMs that scores the visual importance of every token with a pretrained AR VLM and reweighs the masking distribution accordingly, shifting the training signal towards multimodally informative tokens.
    \item We show that focused masking improves over uniform masking both when converting AR VLMs into block diffusion models, where the source model doubles as the teacher, and when fine-tuning existing diffusion VLMs on a specialized task with an external teacher.
    \item Our evaluation shows that \ourmethod produces new state-of-the-art diffusion VLMs at the 4B and 8B scales, recovering most of the performance of the original AR models.
\end{itemize}
\section{Related Work}\label{sec:background}

\begin{figure*}[!ht]
  \centering
  \resizebox{0.89\textwidth}{!}{
%
%
\begin{tikzpicture}[x=1cm, y=1cm]

\vaStage{0}{5.50}{1}{Scoring}
\vaStage{6.40}{11.90}{2}{Focused Masking}
\vaStage{12.80}{19.80}{3}{Training}

\foreach \vaD in {0.18,0.09,0}
  \filldraw[fill=vaPurple!20, draw=vaPurple, line width=1pt, line join=miter]
    (\vaD,{8.46+\vaD}) rectangle ({5.32+\vaD},{9.02+\vaD});
\node[font=\vaFop, text=vaInk, inner sep=0pt] at (2.66,8.74) {Training Corpus};

\node[va data, minimum width=2.6cm, minimum height=2.5cm] (orig) at (1.30,6.71) {};
\node[va data, minimum width=2.6cm, minimum height=2.5cm] (blur) at (4.20,6.71) {};
\vaPhoto{fig/hedgehog.jpg}{0.15}{6.167}{2.30}
\vaPhoto{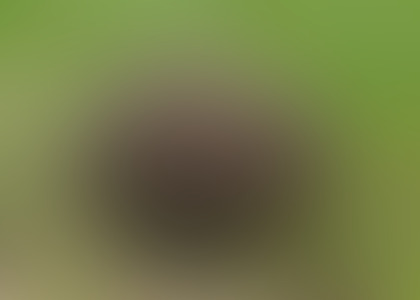}{3.05}{6.167}{2.30}
\node[font=\vaFcap, text=vaInk, inner sep=0pt, align=center] at (1.30,5.807)
  {\textquotedblleft Look! A hedgehog\\in the grass!\textquotedblright};
\node[font=\vaFcap, text=vaInk, inner sep=0pt, align=center] at (4.20,5.807)
  {\textquotedblleft Look! A hedgehog\\in the grass!\textquotedblright};

\vaModel{vaBlue}{22}{0}{3.73}{5.50}{4.96}
\node[font=\vaFmodel, text=vaInk, inner sep=0pt, align=center] at (2.75,4.305)
  {Autoregressive\\Vision-Language Teacher};
\node[va plaque=vaBlue] (frozen) at (2.75,4.96) {\hspace{8pt}Frozen};
\foreach \vaA in {90,30,150}
  \draw[vaBlue, line width=0.7pt, line cap=round]
    ($(frozen.west)+(0.25,0)+(\vaA:0.08)$) -- ($(frozen.west)+(0.25,0)+(\vaA+180:0.08)$);

\node[va op, minimum width=1.9cm, minimum height=0.90cm] (contrast) at (2.75,2.85) {};
\begin{scope}[shift={(2.75,2.85)}]
  \fill[vaInk!55] (-0.62,-0.30) rectangle (-0.36,-0.08);
  \fill[vaInk!55] (0.36,-0.30) rectangle (0.62,0.28);
  \draw[vaInk, line width=0.7pt, line cap=butt] (-0.74,-0.30) -- (0.74,-0.30);
  \draw[vaInk!55, line width=0.6pt, dash pattern=on 1.6pt off 1.4pt] (-0.36,-0.08) -- (0.12,-0.08) (0.36,0.28) -- (-0.12,0.28);
  \draw[{Stealth[length=3.6pt,width=3.6pt]}-{Stealth[length=3.6pt,width=3.6pt]}, vaOrange, line width=1.3pt] (0,-0.08) -- (0,0.28);
\end{scope}

\node[va data, minimum width=5.5cm, minimum height=1.92cm] (vig) at (2.75,0.96) {};
\node[va lab, anchor=west] at (0.19,1.71) {VIG Score};
\vaRow{s}{2.75}{0.34}{w,w,w,w,w,w,w,w}
\vaBars{vaOrange}{s}{0.15,0,0.0375,0.90,0.1125,0.0375,0.525,0}
\foreach \vaV/\vaH [count=\vaI] in {0.4/0.15, 0.0/0, 0.1/0.0375, 2.4/0.90, 0.3/0.1125, 0.1/0.0375, 1.4/0.525, 0.0/0}
  \node[va val, anchor=south] at ($(s-\vaI.north)+(0,{0.08+\vaH+0.06})$) {\vaV};

\draw[va arrow] (1.30,8.46) -- (orig.north);
\draw[va arrow] (4.20,8.46) -- (blur.north);
\draw[va arrow] (orig.south) -- (1.30,4.96);
\draw[va arrow] (blur.south) -- (4.20,4.96);
\draw[va arrow] (1.30,3.73) -- (1.30,2.85) -- (contrast.west);
\draw[va arrow] (4.20,3.73) -- (4.20,2.85) -- (contrast.east);
\draw[va arrow] (contrast.south) -- (vig.north);

\node[va data, minimum width=5.5cm, minimum height=1.39cm] (eq) at (9.15,8.505) {};
\node[va lab, anchor=west] at (6.59,8.99) {Masking Probability};
\vaRow{e}{9.15}{8.15}{w,w,w,w,w,w,w,w}
\vaBars{vaBlue}{e}{0.30,0.30,0.30,0.30,0.30,0.30,0.30,0.30}

\fill[white] (6.40,5.86) rectangle (11.90,7.25);
\fill[vaAmber!32] (6.40,6.71) rectangle (11.90,7.25);
\draw[vaAmber, line width=1.2pt, line join=miter] (6.40,5.86) rectangle (11.90,7.25);
\node[font=\vaFop, text=vaInk, inner sep=0pt] at (9.15,6.98) {Token Reweighing};
\node[text=vaInk, inner sep=0pt, font=\vaFmath] at (9.15,6.285)
  {$\displaystyle {\color{vaBlue}\mbox{\boldmath$p_{i}$}} \;=\; {\color{vaBlue}\mbox{\boldmath$p$}}\;\cdot\;
    \frac{1+\lambda\,{\color{vaOrange}\mathbf{VIG}_{i}}}
         {\mathrm{mean}\left(1+\lambda\,{\color{vaOrange}\mathbf{VIG}}\right)}$};

\node[va data, minimum width=5.5cm, minimum height=1.89cm] (sh) at (9.15,4.355) {};
\node[va lab, anchor=west] at (6.59,5.09) {Masking Probability};
\vaRow{p}{9.15}{3.75}{w,w,w,w,w,w,w,w}
\vaBars{vaBlue}{p}{0.248,0.138,0.166,0.80,0.221,0.166,0.524,0.138}

\fill[white] (7.20,1.61) rectangle (11.10,2.85);
\fill[vaAmber!32] (7.20,2.35) rectangle (11.10,2.85);
\draw[vaAmber, line width=1.2pt, line join=miter] (7.20,1.61) rectangle (11.10,2.85);
\vaDie{7.93}{2.635}
\node[font=\vaFop, text=vaInk, inner sep=0pt] at (9.33,2.6) {Mask Sampling};
\node[text=vaInk, inner sep=0pt, font=\vaFmath] at (9.15,1.98)
  {$\mathrm{mask}_{i} \;\sim\; \mathrm{Bernoulli}\left({\color{vaBlue}\mbox{\boldmath$p_{i}$}}\right)$};

\node[va data, minimum width=5.5cm, minimum height=1.05cm] (masked) at (9.15,0.525) {};
\node[va lab, anchor=west] at (6.59,0.84) {Masked Tokens};
\vaRow{m}{9.15}{0.34}{w,w,w,m,m,w,m,w}

\draw[va arrow] (eq.south) -- (9.15,7.25);
\draw[va arrow] (9.15,5.86) -- (sh.north);
\draw[va arrow] (sh.south) -- (9.15,2.85);
\draw[va arrow] (9.15,1.61) -- (masked.north);
\draw[va arrow] (vig.east) -- (5.95,0.96) -- (5.95,6.285) -- (6.40,6.285);

\node[va data, minimum width=7.0cm, minimum height=1.50cm] (inp) at (16.30,8.45) {};
\node[va lab, anchor=west] at (12.99,8.99) {Multimodal Input};
\vaPhoto{fig/hedgehog.jpg}{12.95}{7.85}{1.26}
\vaRow{i}{17.03}{8.3}{w,w,w,m,m,w,m,w}

\filldraw[fill=vaMagenta!4, draw=vaMagenta!45, line width=0.8pt, line join=miter] (12.8,4.22) rectangle (19.8,4.44);
\filldraw[fill=vaMagenta!4, draw=vaMagenta!45, line width=0.8pt, line join=miter] (12.8,4.52) rectangle (19.8,4.74);
\filldraw[fill=vaMagenta!4, draw=vaMagenta!45, line width=0.8pt, line join=miter] (12.8,6.18) rectangle (19.8,6.4);
\filldraw[fill=vaMagenta!4, draw=vaMagenta!45, line width=0.8pt, line join=miter] (12.8,6.48) rectangle (19.8,6.7);
\filldraw[fill=vaMagenta!10, draw=vaMagenta, line width=1.6pt, line join=miter] (12.8,4.82) rectangle (19.8,6.1);
\vaCapTop{vaMagenta}{10}{12.80}{6.78}{19.80}{7.2}
\vaCapBottom{vaMagenta}{10}{12.80}{3.72}{19.80}{4.14}
\node[font=\vaFbig, text=vaInk, inner sep=0pt, align=center] at (16.30,5.46) {Discrete Diffusion\\Vision-Language Model};
\node[va plaque=vaMagenta] (training) at (18.60,7.2) {\hspace{8pt}Training};
\fill[vaMagenta] ($(training.west)+(0.25,-0.085)$)
  .. controls +(-0.085,0) and +(-0.03,-0.06) .. ++(-0.055,0.105)
  .. controls +(0.035,-0.02) and +(-0.01,-0.05) .. ++(0.065,0.075)
  .. controls +(0.005,-0.06) and +(0.075,0) .. cycle;

\node[va data, minimum width=5.5cm, minimum height=1.05cm] (recon) at (16.30,2.695) {};
\node[va lab, anchor=west] at (13.74,3.01) {Reconstructed Tokens};
\vaRow{o}{16.30}{2.51}{w,w,w,r,r,w,r,w}

\fill[white] (12.80,0) rectangle (19.80,1.67);
\fill[vaMagenta!16] (12.80,1.13) rectangle (19.80,1.67);
\draw[vaMagenta, line width=1.2pt, line join=miter] (12.80,0) rectangle (19.80,1.67);
\node[font=\vaFop, text=vaInk, inner sep=0pt] at (16.30,1.40) {Unmasking Loss};
\node[text=vaInk, inner sep=0pt, font=\vaFmath] at (16.30,0.60)
  {$\displaystyle {\color{vaMagenta}\mbox{\boldmath$\mathcal{L}(\theta)$}} \;=\; -\,\frac{1}{{\color{vaBlue}\mbox{\boldmath$p$}}}
    \sum_{\mathrm{masked}} \log P_{\theta}\left(\mathrm{token}\mid\mathrm{context}\right)$};

\draw[va arrow] (masked.east) -- (12.35,0.525) -- (12.35,8.45) -- (inp.west);
\draw[va arrow] (inp.south) -- (16.30,7.2);
\draw[va arrow] (16.30,3.72) -- (recon.north);

\draw[va arrow] (recon.south) -- (16.30,1.67);
\draw[va arrow] (19.80,8.3) -- (20.29,8.3) -- (20.29,0.565) -- (19.80,0.565);

\end{tikzpicture}}
  \caption{A visualization of the three stages of the \ourmethod pipeline. In the first stage, we use an autoregressive VLM with a clean and blurred image to obtain per-token VIG scores based on the perplexity gap. In the second stage, we use the VIG scores to reweigh the masking probability of every token. The third stage follows the standard discrete diffusion training procedure. Note how masking both the frequently co-occurring ``hedgehog'' and ``grass'' tokens removes the non-visual animal-habitat correlation and leaves only the image as a source of information for the model to reconstruct the tokens.}\label{fig:visabstract}
\end{figure*}
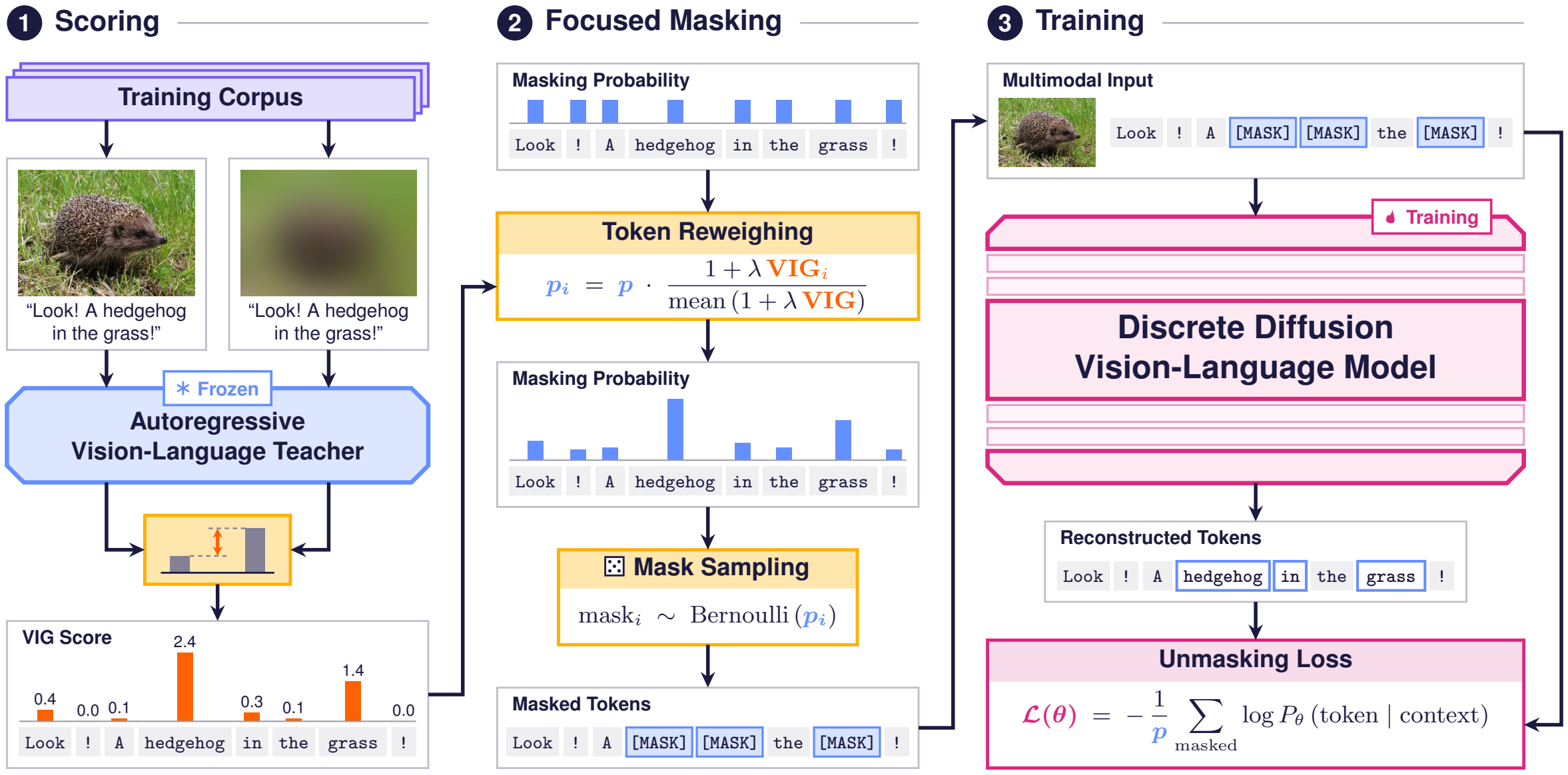

\subsection{Discrete Diffusion}

While diffusion models have been highly successful in image generation, the principle has recently also been adapted to language modeling in the form of discrete diffusion.
In particular, masked discrete diffusion models have been gaining considerable traction~\cite{austin2021structured, shi2024simplified, campbell2022continuous, sun2023scorebased}.
Whereas the original models denoise the entire context at once, the subsequently introduced block diffusion~\cite{arriola2025block} denoises smaller output blocks, making inference more efficient by allowing exact KV caching.
Masked diffusion language models have been successfully scaled to the 7B--8B parameter range~\cite{nie2026large, ye2025dream7bdiffusionlarge} and then scaled further by adaptation from autoregressive (AR) LLMs~\cite{team2026diffusiongemma, bie2025llada2, gong2025scaling}.

Discrete diffusion has also been extended to vision-language models (VLMs).
Several works apply the common LLaVA~\cite{liu2023visual, liu2024improved} pipeline of a vision encoder and a projector into the LLM space to the masked diffusion setting.
Dream-VL~\cite{ye2025dream} and LLaDA-V~\cite{you2026lladav} adapt full-sequence diffusion to vision-language tasks; however, their inability to cache large numbers of input image tokens leads to long inference times.
LaViDa~\cite{li2026lavida} and SDAR-VL~\cite{cheng2026sdar} in turn allow for caching by adapting the Prefix-DLM and block masking approaches to vision-language tasks respectively.
A promising approach to efficient training of diffusion VLMs is to convert AR VLMs into block diffusion models.
DiffusionVL~\cite{zeng2026diffusionvl} and Fast-dVLM~\cite{wu2026fast} both show that converting a diffusion language model into a diffusion VLM is more expensive than converting an AR VLM into one.
Another active line of research unifies vision and language generation in a single diffusion model, as exemplified by Lumina-DiMOO~\cite{xin2025lumina}, MMaDA~\cite{yang2026mmada}, and LLaDA-o~\cite{you2026lladao}.

\subsection{Selective Language Modeling}




The standard training procedure of AR LLMs treats all loss tokens equally, regardless of their informativeness.
A recent line of work proposes to curate the individual tokens of the training samples in order to filter out noise and uninformative content.
Rho-1~\cite{lin2024not} scores the importance of every token with a reference model and focuses the loss on the tokens with higher scores, resulting in significant performance gains.
Token Cleaning~\cite{pang2025token} adapts this approach to fine-tuning, while ssToken~\cite{qin2026sstoken} replaces the fixed reference model with prior states of the model being trained.
For vision-language tasks, PRIOR~\cite{chenPrioritizing} uses a reference language model trained on caption texts, while Lee and Hwang~\cite{lee2026focusing} use the difference between the scores of a reference model with and without the visual information.

The standard training of discrete diffusion models entails masking a subset of the tokens in the sequence and training the model with a reconstruction loss.
By default, the masked tokens are chosen uniformly at random, regardless of their informativeness.
Several works explore alternative masking strategies that prioritize the masking of more informative tokens.
DSFT~\cite{chen2025dsft} introduces rule-based masking for mathematical and logical problems, which prioritizes numerical tokens and imposes a curriculum on the masking ratios.
GIFT~\cite{xu2026gift} adjusts the masking probability of each token based on its entropy, computed in an additional fully masked forward pass.
CSL~\cite{jin2026towards} identifies a subset of tokens as causal shortcuts that promote reasoning and masks them in parallel with the remaining tokens.
While these works focus on improving mathematical and logical reasoning, to the best of our knowledge, no prior work has explored specialized masking strategies in multimodal settings.

\section{Methodology}\label{sec:method}

In this section, we present our training framework for multimodal discrete diffusion models.
In \Cref{sec:meth_prelim}, we review the standard block discrete diffusion approach that it builds upon, including the training objective and the inference procedure.
In \Cref{sec:meth_vig}, we describe the scoring procedure, where a teacher autoregressive model is used to estimate the cross-modal importance of every token.
Finally, in \Cref{sec:meth_focmask} we introduce the focused masking scheme, which prioritizes masking of the tokens with higher importance scores, shifting the training signal towards them.
A visualization of our approach can be seen in \Cref{fig:visabstract}.

\subsection{Preliminary}\label{sec:meth_prelim}

For a sequence of tokens $\textbf{x}$, the standard block discrete diffusion approach~\cite{arriola2025block} partitions it into a sequence of $L$-token blocks $\textbf{x}^1, \dots, \textbf{x}^B$
and models the sequence likelihood block-autoregressively:
\begin{equation}
  \log P_\theta (\textbf{x}) = \sum_{i=1}^B \log P_\theta \left(\textbf{x}^i | \textbf{x}^{<i} \right),
\end{equation}
where the preceding blocks $\textbf{x}^{<i}$ condition the discrete diffusion modeling of the block $\textbf{x}^i = \left(x^i_1, \dots, x^i_L\right)$.
Following the standard masked diffusion procedure~\cite{shi2024simplified}, this modeling is done by sampling a noise level $t \in (0, 1)$, creating the binary noise mask $M_t \in \left\{0, 1\right\}^L$ with each
position being set to $0$ with probability $t$, and masking the $0$-positions in $\textbf{x}^i$ with a special \texttt{[MASK]} token, obtaining the noised block $\textbf{x}^i_t$.
The model is trained to recover the masked tokens from the noised block and the preceding clean blocks, minimizing the Negative Evidence Lower Bound loss over the masked positions weighted by the inverse masking rate:

\begin{equation}
  \mathcal{L}(\theta) = - \mathbb{E}_{t, M_t} \left[ \frac{1}{t} \sum_{\ell : M_{t, \ell} = 0} \log P_\theta \left(x^i_\ell | \textbf{x}^i_t,
\textbf{x}^{<i} \right) \right].
\end{equation}

To alleviate the training instability and inefficiency caused by the varied number of loss tokens, Li~\etal~\cite{li2026lavida} propose a \textbf{complementary masking} scheme, where each answer block is duplicated and the second copy is masked with a binary complement mask $\overline{M_{t}}$.
This approach has been shown to increase performance and training stability at a minor computational cost when the number of answer tokens is significantly below that of the prompt tokens.

To generate the next block at inference time, the block is initialized with \texttt{[MASK]} tokens and passed through the model multiple times, predicting a token for every mask and re-masking low-confidence predictions.
Usual remasking approaches include committing the top-k most confident tokens or those with a confidence score above a set threshold.

\subsection{Visual Importance Scoring}\label{sec:meth_vig}
To estimate the cross-modal importance of every token in the sequence $\textbf{y}=(y_1, \dots, y_N)$, we measure how much its prediction depends on the visual content of the input image $I$.
For this purpose, we use the Visual Information Gain (VIG) score proposed by Lee and Hwang~\cite{lee2026focusing}, where a heavy Gaussian blur is applied to $I$, resulting in an image $I^*$ that preserves only its coarse color layout.
The VIG score is then defined as the log-ratio of the token perplexities $PPL_\phi$ under the blurred and the original image, computed by a teacher autoregressive model $\phi$:

\begin{equation}
  s_\ell = \log \left(\frac{PPL_\phi(y_\ell\ |\ y_{<\ell}, I^*) }{PPL_\phi(y_\ell\ |\ y_{<\ell}, I)}\right).
\end{equation}

A higher score indicates that the image content makes the token more predictable, while tokens that can be autoregressively inferred from the language context alone receive scores close to $0$.
Compared to removing the image entirely, blurring keeps the input format and the number of visual tokens unchanged so that the score isolates the contribution of the visual content.
This approach is particularly well-suited to the common practice of initializing diffusion models from pretrained autoregressive models~\cite{wu2026fast, zeng2026diffusionvl, bie2025llada2}, where the source autoregressive model can be naturally utilized as the teacher without requiring an external scoring model.
Another benefit of this approach is the ability to precompute $s_\ell$, reducing the memory requirements and the teacher inference time during training.

\begin{table*}[t!]
\resizebox{\textwidth}{!}{%
\begin{tabular}{@{}lccccccccccc@{}}
\toprule
\textbf{Model} & \textbf{\begin{tabular}[c]{@{}c@{}}\# Training\\ Samples\end{tabular}} & \textbf{AI2D} & \textbf{\begin{tabular}[c]{@{}c@{}}CharXiv \\ (Description)\end{tabular}} & \textbf{\begin{tabular}[c]{@{}c@{}}CharXiv \\ (Reasoning)\end{tabular}} & \textbf{RWQA} & \textbf{MMMU} & \textbf{CVBench} & \textbf{BLINK} & \textbf{\begin{tabular}[c]{@{}c@{}}CaptionQA \\ (score)\end{tabular}} & \textbf{\begin{tabular}[c]{@{}c@{}}CAPability \\ (F1)\end{tabular}} & \textbf{Avg.} \\ \midrule
\scaleplaque{4B Scale} \\ \midrule
{\color[HTML]{9B9B9B} \begin{tabular}[c]{@{}l@{}}Molmo2-4B (AR)\end{tabular}} & {\color[HTML]{9B9B9B} -} & {\color[HTML]{9B9B9B} 85.6} & {\color[HTML]{9B9B9B} 73.1} & {\color[HTML]{9B9B9B} 39.0} & {\color[HTML]{9B9B9B} 74.9} & {\color[HTML]{9B9B9B} 49.9} & {\color[HTML]{9B9B9B} 80.1} & {\color[HTML]{9B9B9B} 56.2} & {\color[HTML]{9B9B9B} 76.5} & {\color[HTML]{9B9B9B} 60.0} & {\color[HTML]{9B9B9B} 66.1} \\ \midrule
Fast-dVLM 3B (MDM) & 2M & 79.7 & 59.0\td & 28.9\td & 65.1 & 44.6 & 71.7\td & 45.7\td & 59.0\td & 43.4\td & 55.2 \\
SDAR-VL-Instruct 4B & 16.4M & 79.1 & 52.9\td & 33.4\td & 67.6 & 49.4 & 73.1\td & 52.8 & 65.2\td & 54.2\td & 58.6 \\ \midrule
Uniform Masking 4B & 0.65M & \textbf{84.7} & 60.7 & 39.5 & \textbf{76.3} & 49.8 & 80.2 & 63.2 & 75.6 & 58.7 & 65.4 \\
\textbf{\ourmethod (ours) 4B} & 0.65M & \textbf{84.7} & \textbf{66.5} & \textbf{42.1} & 76.1 & \textbf{50.8} & \textbf{81.1} & \textbf{63.8} & \textbf{80.5} & \textbf{64.1} & \textbf{67.7} \\ \midrule
\scaleplaque{8B Scale} \\ \midrule
{\color[HTML]{9B9B9B} \begin{tabular}[c]{@{}l@{}}Molmo2-8B (AR)\end{tabular}} & {\color[HTML]{9B9B9B} -} & {\color[HTML]{9B9B9B} 86.6} & {\color[HTML]{9B9B9B} 69.1} & {\color[HTML]{9B9B9B} 40.7} & {\color[HTML]{9B9B9B} 75.2} & {\color[HTML]{9B9B9B} 52.6} & {\color[HTML]{9B9B9B} 83.7} & {\color[HTML]{9B9B9B} 53.6} & {\color[HTML]{9B9B9B} 76.4} & {\color[HTML]{9B9B9B} 60.1} & {\color[HTML]{9B9B9B} 66.4} \\ \midrule
Dream-VL 7B & 10.5M & 80.6 & 56.5\td & 37.9\td & 68.4 & 51.8 & 74.2\td & 49.2\td & 50.5\td & 39.6\td & 56.5 \\
LLaDA-o 8B & \textgreater 50M & 79.3 & 64.2\td & 38.1\td & 64.1\td & 44.9 & 78.5\td & 46.7\td & 62.1\td & 44.9\td & 58.1 \\
SDAR-VL-Instruct 8B & 16.4M & 79.9 & 60.2\td & 35.1\td & 66.5 & \textbf{53.0} & 75.6\td & 52.9 & 66.3\td & 55.0\td & 60.5 \\ \midrule
Uniform Masking 8B & 0.65M & \textbf{86.4} & 63.5 & 41.4 & 76.1 & 51.3 & 82.2 & 60.2 & 76.3 & 60.8 & 66.5 \\
\textbf{\ourmethod (ours) 8B} & 0.65M & \textbf{86.4} & \textbf{65.8} & \textbf{43.3} & \textbf{76.2} & 52.4 & \textbf{83.7} & \textbf{63.2} & \textbf{80.9} & \textbf{65.6} & \textbf{68.6} \\ \bottomrule
\end{tabular}
}
\caption{Performance comparison on vision-language benchmarks. Best results among diffusion models are \textbf{bolded}. All models are evaluated in the highest-performance setting of unmasking the top-1 most confident token. \textdagger\ marks the evaluations of diffusion VLMs performed by us using the official weights and codebases.}
\label{tab:mainresults}
\end{table*}

\subsection{Focused Masking}\label{sec:meth_focmask}

Compared to the teacher forcing approach employed for training autoregressive models~\cite{williams1989learning}, diffusion models suffer from loss sparsity, where only a fraction of the tokens is masked during a single training step.
This fraction is chosen uniformly, without any regard for the informativeness of the masked tokens and the contextual information provided by the remaining non-masked tokens.
This drawback is especially significant in the case of multimodal models, where a large portion of tokens can be reconstructed from language context alone~\cite{ye2026not}, potentially leading to training steps where no cross-modal interaction is trained.

We hypothesize that prioritizing masking of certain cross-modally important tokens during training leads to a more performant diffusion VLM.
Aside from the primary beneficial effect of shifting the loss towards multimodally informative tokens, this shift also reduces undesirable correlations within the remaining context -- for example, if a certain foreground object in the image is more likely to appear on a certain background, then simultaneously masking tokens related to both will promote better grounding as opposed to learning object-background correlations.
To verify this hypothesis, we propose \textbf{Fo}cused \textbf{Di}ffusion (\emph{\ourmethod}), a discrete diffusion training framework that uses external token importance scores to reweigh the token masking.
Formally, let $s_\ell \in \mathbb{R}$ be the importance score of the token $x^i_\ell$, with higher scores marking tokens that should be masked more often.
We map the scores to masking multipliers 
\begin{equation}\label{eq:lambda}
m_\ell = \max\left(m_{\min}, 1 + \lambda s_\ell\right),
\end{equation}
where the \emph{amplifier} $\lambda \geq 0$ controls the strength of the reweighing and the floor $m_{\min} > 0$ keeps the masking probability of every token non-zero.
The uniform masking rate $t$ is then replaced by the position-specific rates
\begin{equation}
  t_\ell = \min \left(1, \frac{L \, m_\ell}{\sum_{k=1}^{L} m_k} \, t \right),
\end{equation}
thus redistributing the masking budget towards the high-scoring tokens while maintaining the expected number of masked tokens at $t\cdot L$ (up to the clamping of the probabilities exceeding $1$).
The noise mask $M_t$ is sampled with each position $\ell$ set to $0$ with probability $t_\ell$, while the loss retains the $1/t$ weight.
As a result, the expected loss weight of the token $x^i_\ell$ becomes $t_\ell / t$ instead of $1$, shifting the training signal towards the important tokens at the expense of the rest of the block.
Setting $\lambda = 0$ recovers uniform masking.

In summary, \ourmethod uses the VIG scores computed by a teacher autoregressive model as the importance scores for the focused masking, shifting the masking budget towards the tokens whose prediction depends most on the visual content of the input image.
The framework modifies only the sampling of the noise mask during training, leaving the model architecture and the inference procedure unchanged, allowing for synergy with other approaches.

\section{Experiments}\label{sec:experiments}





\subsection{Experiment Setup}\label{sec:setup}
\paragraph{Model Architecture}
Prior work shows that converting a pretrained autoregressive (AR) model to discrete diffusion is significantly more data-efficient than training a diffusion model from scratch~\cite{gong2025scaling, ye2025dream7bdiffusionlarge}.
In particular, Zeng~\etal~\cite{zeng2026diffusionvl} show that the most effective approach is to fine-tune a pretrained AR VLM on multimodal instruction-following data with a masked discrete diffusion objective.
Following this approach, we choose the 4B and 8B variants of Molmo2~\cite{clark2026molmo2} as our base models due to their strong performance and fully open pipeline.
Specifically, we initialize from their SFT-stage checkpoints and continue training with the block diffusion objective.

We use a block size of $L = 8$ and pad every sequence to a multiple of the block size with \texttt{[EoS]} tokens.
Similar to prior work~\cite{wu2026fast,li2026lavida}, we build a block-autoregressive attention mask over the entire clean sequence and append the noised blocks to the sequence, with each noised block sharing the position ids of its clean counterpart and attending to the preceding clean context.
We use FlexAttention kernels~\cite{dong2025flexattention} for efficient attention computation.
As the model is trained only on the assistant-turn tokens, only blocks containing the assistant's response are duplicated and noised.
Both the baselines and \ourmethod use two noised copies of each trained block, which stabilizes training and provides a denser loss signal.
We retain the bidirectional attention among image tokens used in Molmo2.

\paragraph{Training Data}
Since the Molmo2 pipeline is fully open, we use the training datasets from the SFT stage of the base models, staying close to their original training distribution to ease the adaptation from an AR to a diffusion training objective and ensure that any change in performance stems from the training objective rather than from new data.
We focus on general single-image tasks and therefore remove the pointing, tracking, multi-image, and video tasks from the training mixture.
The resulting training mixture consists of the following datasets:
\begin{itemize}
    \item \textbf{PixMo}~\cite{deitke2025molmo} and \textbf{LLaVA}~\cite{liu2023visual} for captioning, dialogue, and general instruction following;
    \item \textbf{AI2D}~\cite{kembhavi2016ai2diagram}, \textbf{ChartQA}~\cite{masry2022chartqa}, \textbf{CoSyn}~\cite{yang2025scalingcosyn}, \textbf{DocVQA}~\cite{mathew2021docvqa}, and \textbf{TextVQA}~\cite{textvqa} for both natural and synthetic chart, text, and document understanding;
    \item \textbf{OK-VQA}~\cite{marino2019ok} and \textbf{A-OKVQA}~\cite{schwenk2022aokvqa} for general knowledge visual question answering (VQA);
    \item \textbf{Tülu 3}~\cite{lambert2024tulu} for text-only instruction following, included to preserve the performance on language tasks.
\end{itemize}

Following the original Molmo2 pipeline, the batches are sampled with dataset-specific coefficients, which allows for a more granular control over the training mixture.
In total, we train on 644\,072 samples with no multi-stage pipelines.
A detailed list of the dataset splits and their sampling probabilities is provided in \Cref{sec:supp:data}.

\paragraph{Training}
We train with the AdamW~\cite{loshchilov2018adamw} optimizer at a learning rate of $4 \times 10^{-5}$, using a cosine decay schedule with a linear warmup.
Following Hong~\etal~\cite{hong2026understanding}, we sample the noise level $t$ from $\mathcal{N}\left(0.5, 0.1^2\right)$ to improve training stability. We set $\lambda = 1$ and $m_{min} = 0.1$.
We use sequence packing to form 8192-token sequences and train with a batch size of 256.
To maintain the general language capabilities of the model, we apply focused masking to 75\% of each batch and use complementary masking~\cite{li2026lavida} for the remaining 25\% as well as for all text-only samples.
The VIG scores are precomputed for the 4B and 8B training runs with the respective AR Molmo2 models as the teacher $\phi$, the same models that are then used for conversion to diffusion.
During training, the VIG scores are loaded from disk, avoiding allocating additional memory and compute to the teacher.
The uniform masking baselines are trained in the same setting.
A training run requires 36 and 76 Nvidia GH200 hours for the 4B and 8B models respectively.

\paragraph{Inference and Evaluation}
We evaluate \ourmethod and the baselines on the following benchmarks: AI2D~\cite{kembhavi2016ai2diagram} and CharXiv~\cite{wang2024charxiv} for chart and diagram understanding; RealWorldQA (RWQA)~\cite{xai_realworldqa_2024}, BLINK~\cite{fu2024blink}, and MMMU~\cite{yue2024mmmu} for general single- and multi-image VQA; CVBench~\cite{tong2024cambrian} for vision-centric VQA; and CaptionQA~\cite{yang2026captionqa} and CAPabilityBench~\cite{liu2026capability} for captioning quality.
Unless stated otherwise, all models are evaluated by committing only the single most confident token per forward pass (top-1), which shows their performance ceiling.
Below we refer to CaptionQA and CAPabilityBench as \emph{caption} datasets and to the rest as \emph{VQA} datasets, with the respective scores denoting the average performance of the model on the subset.
For tasks that require LLM-as-a-judge evaluation, we use DeepSeek-v4.1-Flash-1017~\cite{xu2026deepseek} as the judge.
Further details on the evaluation protocols can be found in \Cref{sec:supp:eval}.

\begin{figure}
    \centering
    \includegraphics[width=\linewidth]{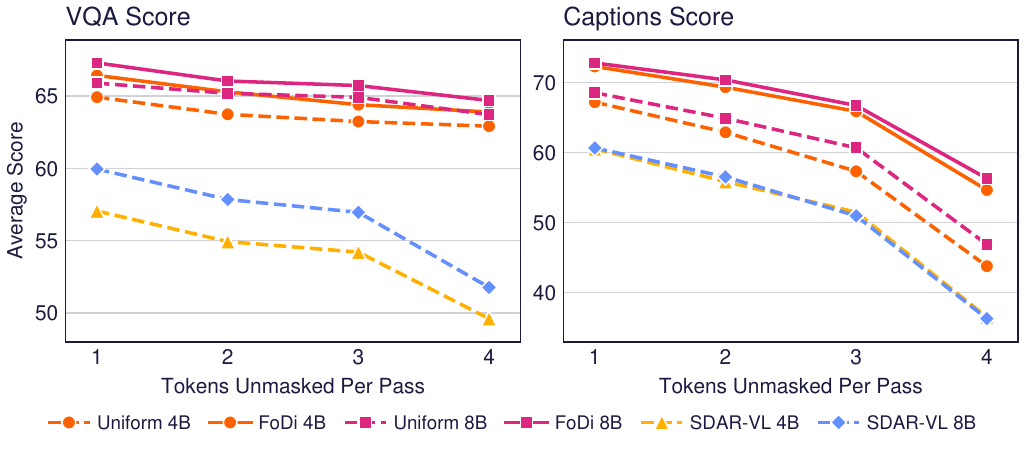}
    \caption{The performance-speed tradeoff of the prior state of the art, uniformly-masked baselines, and \ourmethod, split across VQA (left) and Captioning (right) tasks. Dashed and solid lines denote models trained with uniform and focused masking respectively.}
    \label{fig:topk}
\end{figure}

\subsection{Comparison to State-of-the-Art}
\paragraph{Benchmark Results}
As shown in \Cref{tab:mainresults}, \ourmethod consistently outperforms the uniform masking baseline and the prior state of the art, matching or surpassing the original AR models.
Although we train on an order of magnitude less data, we exceed the performance of the prior state-of-the-art models by a large margin due to the initialization from a powerful AR model.
The improvement over uniform masking is especially large on CaptionQA and CAPabilityBench, where a language-only judge LLM has to correctly answer questions about the image using only the caption generated by the evaluated VLM.
The qualitative examples in \Cref{sec:qualitative} illustrate that the captions produced by \ourmethod are indeed more informative.

\paragraph{Multi-Token Prediction}
\Cref{fig:topk} shows the performance of \ourmethod, the uniform masking baseline, and the best-performing prior work for different numbers $k$ of tokens committed per forward pass.
Not only does \ourmethod outperform the uniform masking baseline in all settings, but on captioning it also loses a smaller share of its single-token performance as $k$ grows (23--24\% compared to 32--35\% at $k = 4$), while on VQA both models lose 3--4\%.
On all benchmarks, the performance of \ourmethod declines significantly slower than that of SDAR-VL, the prior state of the art.

\subsection{Specialized Fine-Tuning}

\begin{table}[t]
\resizebox{\columnwidth}{!}{%
\begin{tabular}{@{}lcccc@{}}
\toprule
\textbf{Model} & \textbf{\begin{tabular}[c]{@{}c@{}}\% Valid \\ Prediction\end{tabular}} & \textbf{AP@50} & \textbf{\begin{tabular}[c]{@{}c@{}}Avg.\\ Recall\end{tabular}} & \textbf{\begin{tabular}[c]{@{}c@{}}Mean Avg.\\ Recall\end{tabular}} \\ \midrule
\multicolumn{5}{c}{\textbf{VG150}} \\ \midrule
SGG Uniform 4B & 66.6 & \textbf{12.6} & 5.8 & 2.0 \\
\textbf{SGG Focused 4B} & \textbf{67.8} & 11.6 & \textbf{7.1} & \textbf{2.5} \\ \midrule
SDAR-SGG Uniform 4B & 54.5 & 9.8 & 3.1 & 0.9 \\
\textbf{SDAR-SGG Focused 4B} & \textbf{75.7} & \textbf{11.2} & \textbf{4.8} & \textbf{1.2} \\ \midrule
\multicolumn{5}{c}{\textbf{PSG}} \\ \midrule
SGG Uniform 4B & 98.1 & \textbf{38.4} & 22.2 & 15.9 \\
\textbf{SGG Focused 4B} & \textbf{98.9} & 38.3 & \textbf{23.9} & \textbf{17.1} \\ \midrule
SDAR-SGG Uniform 4B & 92.9 & \textbf{33.2} & 18.4 & 14.3 \\
\textbf{SDAR-SGG Focused 4B} & \textbf{95.2} & 33.1 & \textbf{19.8} & \textbf{15.6} \\ \bottomrule
\end{tabular}%
}
\caption{The performance of the fine-tuned \ourmethod 4B (SGG Uniform and Focused) and SDAR-VL 4B (SDAR-SGG Uniform and Focused) models on scene graph datasets PSG and VG150.}
\label{tab:sggsft}
\end{table}

\paragraph{Setup}
To further evaluate \ourmethod, we test whether focused masking transfers to (a) different starting models and (b) different domains with specialized teachers.
To this end, we fine-tune the 4B \ourmethod and SDAR-VL-Instruct models on the specialized task of Scene Graph Generation (SGG).
The task consists of generating a JSON representation of a given scene, containing the objects with their bounding boxes and the predicates denoting the relations between them.
The performance is measured by the following metrics:
\begin{itemize}
    \item \textbf{\% Valid Prediction}: the fraction of predictions that are valid scene graph JSONs;
    \item \textbf{AP@50}: the average precision of object localization at an IoU threshold of 0.5;
    \item \textbf{Avg. Recall}: the relation recall averaged over all relations in the dataset, which underrepresents rare predicates;
    \item \textbf{Mean Avg. Recall}: the relation recall computed per predicate and averaged across predicates, which gives equal weight to rare predicates.
\end{itemize}
We train both models with uniform and with focused masking for two epochs on the combined training splits of PSG~\cite{yang2022panoptic} and VG150~\cite{krishna2017visual}.
As a strong specialized autoregressive teacher, we use R1-SGG 2B~\cite{r1sgg}, precomputing the VIG scores for the training splits and loading them at training time.
The training hyperparameters are identical across all settings and mirror those in \Cref{sec:setup}.
Fine-tuning of SDAR-VL maintains its native block size of 4.
Further details on the training setup are provided in \Cref{sec:supp:sgg}.

\paragraph{Results}
As shown in \Cref{tab:sggsft}, focused masking outperforms uniform masking on the valid prediction and recall metrics, while the differences vary on grounding (AP@50).
This improvement holds for both starting models: the \ourmethod model, which was already pretrained with focused masking, and the SDAR-VL model, which was trained in an entirely different way, without adaptation from an autoregressive model and with uniform masking only.
The gain is larger on VG150, the harder of the two benchmarks~\cite{feng2026sgg}, which remains challenging even for state-of-the-art models such as R1-SGG.
This setting is also more challenging for focused masking than the one in \Cref{sec:setup}, where the student is initialized from the teacher, as here the teacher comes from an entirely different model family than the students.
Nevertheless, despite these challenges, we see increased performance for two different models with distinct architectures and training procedures. 
We leave a more detailed exploration of this setting to future work.

\begin{figure*}[!ht]
  \centering
  \resizebox{0.89\textwidth}{!}{
\begin{tikzpicture}[x=1cm,y=1cm]
  \newcommand{\ccEmbStd}{%
  The image depicts a cluttered bicycle workshop, viewed from above, with a focus on a small, rectangular metal table in the center. The table is scattered with various tools, including a silver wrench, a pair of pliers with orange handles, a screwdriver, and a black book. A person's right arm, clad in a black short-sleeved shirt, reaches out towards the table, while their left leg, dressed in \ccS{blue jeans and brown} shoes, is partially visible. The floor is covered with black rubber tiles, and to the left of the table, a bicycle tire with a silver rim and black rubber is noticeable. In the background, a larger wooden workbench is cluttered with miscellaneous items, including a roll of paper towels, \ccS{a spray can}, and a blue box. The workshop is filled with additional bicycle parts, tools, and boxes, contributing to the overall sense of organized chaos.}
  \newcommand{\ccEmbFodi}{%
  In this detailed photograph of a cluttered bicycle workshop, a man, identifiable by his right arm, leg, and shoes, is reaching \ccF{for a black tool} on a small, square metal table. The table, \ccF{covered in white spray paint}, holds various tools including a silver wrench, \ccF{two} screwdrivers, \ccF{one with a black and blue handle and the other with a black handle}, and a pair of orange-handled pliers. A black book and a \ccF{yellow-handled tool} are also visible on the table. The man stands on a black rubber mat \ccF{with raised dots}, near a bicycle tire with a silver rim and black rubber. \ccF{The workshop floor is scattered with additional bicycle wheels, a red hose, and a white bucket.} Behind the man is a long wooden bench \ccF{with a white top}, laden with more tools, a roll of paper towels, a blue box, and \ccF{a white box with red paint}. The background features \ccF{a white pegboard wall with hanging tools and clear plastic bins filled with miscellaneous items}, adding to the workshop's busy atmosphere.}
  \newcommand{\ccDocStd}{%
  The image is a detailed chart titled ``Major Changes in Project Outlays from 2018 to 2028,'' sourced from the Congressional Budget Office. The chart is divided into three columns: ``Outays,'' ``Change (Percentage Points),'' and ``Major Reasons for Change.'' The ``Outays'' column lists five categories: Social Security, Major Health Care Programs, Other Mandatory Spending, Discretionary Spending, and Net Interest. The ``Change (Percentage Points)'' column shows the difference in percentage points between 2018 and 2028 for each category. The ``Major Reasons for Change'' column provides explanations for these changes, such as the aging of the population, rising costs of health care, caps on funding, inflation less than GDP growth, and accumulating debt with rising interest rates. The chart uses \ccS{a color scheme of white, black, gray, and dark blue}, with the data presented in a clear, easy-to format.}
  \newcommand{\ccDocFodi}{%
  \ccF{Figure 2-2}: Major Changes in Projected Outlays from 2018 to 2028 This detailed chart illustrates the changes in projected outlays \ccF{as a percentage of gross domestic product (GDP)} from 2018 to 2028. The outlays are categorized into five areas: Social Security, Major Health Care Programs, Other Mandatory Spending, Discretionary Spending, and Net Interest. The chart includes columns for the outlays in 2018 and 2028, the change in percentage points, and the major reasons for each change.
  \ccItem Social Security: \ccF{The outlay increased from 4.9\% in 2018 to 6.0\% in 2028, a change of 1.1 percentage points.} The primary reason for this increase is the aging of the population.
  \ccItem Major Health Care Programs: \ccF{The outlay rose from 5.3\% in 2018 to 6.6\% in 2028, a change of 1.3 percentage points.} The reasons include the aging of the population and rising costs of health care.
  \ccItem Other Mandatory Spending: \ccF{The outlay decreased from 2.7\% in 2018 to 2.4\% in 2028, a change of -0.3 percentage points.} The reasons for this decrease are attributed to factors.
  \ccItem Discretionary Spending: \ccF{The outlay dropped from 6.4\% in 2018 to 5.4\% in 2028, a change of -1.0 percentage points.} The reasons include caps on funding and inflation less than GDP growth.
  \ccItem Net Interest: \ccF{The outlay increased from 1.6\% in 2018 to 3.1\% in 2028, a change of 1.5 percentage points.} The reasons are accumulating debt and rising interest rates.
  \par\vskip 3.2pt\noindent
  The source of this data is the Congressional Budget Office, and \ccF{GDP stands for gross domestic product. The outlays as a percentage of GDP have been adjusted to exclude the effects of timing shifts. The Major Health Care Programs category includes spending for Medicare (net of premiums and other offsetting receipts), Medicaid, the Children's Health Insurance Program, and outlays to subsidize health insurance purchased through marketplaces established under the Affordable Care Act and related spending.}}
  \ccCard{emb}{11.50}{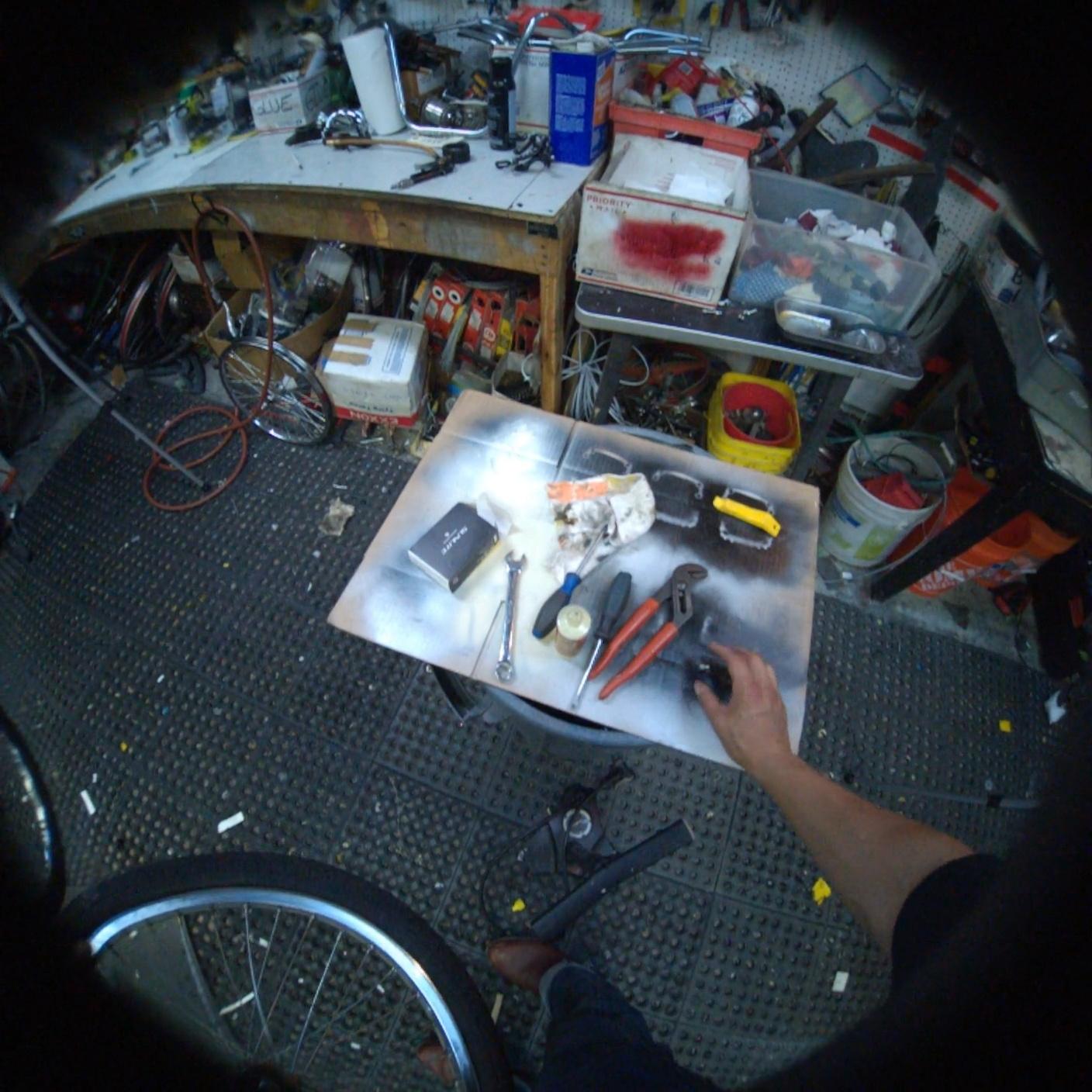}{3.84}{13}{\ccEmbStd}{\ccEmbFodi}
  \begin{scope}[shift={($(emb.south west)+(0,-\ccGap)$)}]
    \ccCard{doc}{8.10}{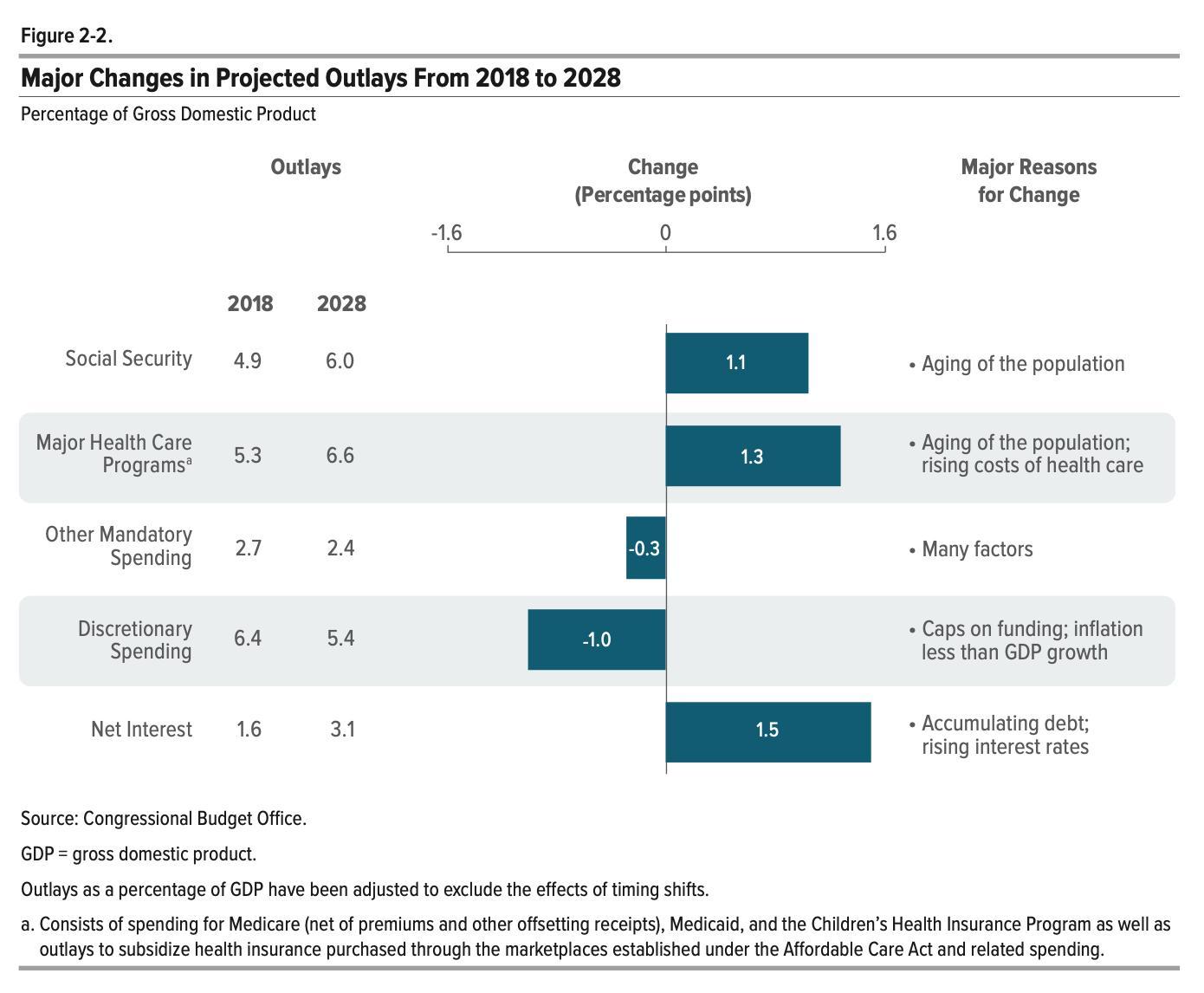}{3.84}{11}{\ccDocStd}{\ccDocFodi}
  \end{scope}
\end{tikzpicture}%
}
  \caption{Qualitative comparison of CaptionQA captions produced by uniform masking and \ourmethod at the 8B scale, with both models using the same generic ``Describe the image'' prompt.
The highlighted differences showcase the increased detail in the captions produced by \ourmethod, and demonstrate the reason behind our method's improved performance on captioning tasks.}\label{fig:captions}
\end{figure*}

\subsection{Ablations}

\begin{table}[t]
\resizebox{\columnwidth}{!}{%
\begin{tabular}{@{}lccc@{}}
\toprule
\textbf{Model} & \multicolumn{1}{l}{\textbf{VQA Score}} & \multicolumn{1}{l}{\textbf{Captions Score}} & \multicolumn{1}{l}{\textbf{All Avg.}} \\ \midrule
Uniform Masking 4B & 64.9 & 68.2 & 65.6 \\
\ourmethod 4B $\lambda=1$ & \textbf{66.4} & 72.3 & \textbf{67.7} \\
\ourmethod 4B $\lambda=2$ & 66.2 & 72.7 & 67.6 \\
\ourmethod 4B $\lambda=3$ & 66.2 & 72.8 & \textbf{67.7} \\
\ourmethod 4B $\lambda=4$ & 65.8 & \textbf{73.5} & 67.5 \\
\ourmethod 4B $\lambda=5$ & 64.5 & 71.8 & 66.1 \\ \bottomrule
\end{tabular}%
}
\caption{An ablation study on the amplifier $\lambda$ at the 4B scale.}
\label{tab:amp_sweep}
\end{table}

\paragraph{Amplification}
We ablate the focusing amplifier $\lambda$ from \Cref{eq:lambda} by training the 4B models with varying amplification in the same setting as described in \Cref{sec:setup}.
As shown in \Cref{tab:amp_sweep}, the behavior of the model differs across the types of tasks.
The average score on the VQA tasks shows a significant boost over uniform masking and then decays slightly with further increases of $\lambda$, while the captioning performance grows consistently up to $\lambda = 4$, where the VQA score starts to fall rapidly.
At $\lambda = 5$, both metrics degrade significantly, which corresponds to the point where the tokens with high VIG scores are masked with a probability close to one.
The trends on the individual benchmarks are discussed in \Cref{sec:supp:lambda}.

\begin{table}[t]
\resizebox{\columnwidth}{!}{%
\begin{tabular}{@{}lccccc@{}}
\toprule
\textbf{Model} & \textbf{\% Focused} & \textbf{\% Comp.} & \textbf{VQA Score} & \textbf{Captions Score} & \textbf{All Avg.} \\ \midrule
Uniform 4B & - & - & 64.9 & 68.2 & 65.6 \\
Comp. 4B & 0 & 100 & 64.7 & 67.4 & 65.3 \\ \midrule
\multirow{3}{*}{\ourmethod 4B} & 50 & 50 & 65.5 & 69.2 & 66.3 \\
 & 75 & 25 & \textbf{66.4} & \textbf{72.3 }& \textbf{67.7} \\
 & 90 & 10 & 65.2 & 71.6 & 66.7 \\ \bottomrule
\end{tabular}%
}
\caption{An ablation of the mixture between Focused and Complementary (Comp.) masking, as well as the uniform masking and the fully complementary masking baselines.}
\label{tab:percent_sweep}
\end{table}

\paragraph{Focused Masking Fraction}
To stabilize the language performance and fluency of the model, we apply complementary masking to a fraction of the samples in every training batch instead of using focused masking for all of them.
We ablate the fraction of samples to which complementary masking is applied.
\Cref{tab:percent_sweep} compares the performance of uniform masking, fully complementary masking, and three mixtures of focused and complementary masking.
In our experiments, the split of 75\% focused and 25\% complementary masking provides the best results on both the VQA and the captioning benchmarks, which is the reason we select it for the main \ourmethod model.

\begin{table}[t]
\resizebox{\columnwidth}{!}{%
\begin{tabular}{@{}lcc@{}}
\toprule
\textbf{Model} & \textbf{Local AR-ness} & \textbf{Global AR-ness} \\ \midrule
Random Unmasking Order & 0.111 & 0.340 \\ \midrule
Uniform Masking 4B & 0.454 & 0.656 \\
\ourmethod 4B & 0.462 & 0.648 \\ \midrule
Uniform Masking 8B & 0.456 & 0.659 \\
\ourmethod 8B & 0.467 & 0.657 \\ \bottomrule
\end{tabular}%
}
\caption{Autoregressive-ness metrics for the uniformly-masked baselines and our \ourmethod models recorded on CaptionQA. }
\label{tab:arness}
\end{table}

\paragraph{AR-ness}
As the VIG scores used for focused masking are obtained from an autoregressive model, a natural concern is that \ourmethod could shift the model towards autoregressive decoding patterns.
To test this, we adopt the local and global autoregressive-ness (AR-ness) metrics introduced by Gong~\etal~\cite{gong2026diffucoder}.
Here, \emph{local AR-ness} measures how likely the model is to fill the token immediately following the one filled at the previous step, while \emph{global AR-ness} measures how likely it is to fill the leftmost masked position.
Both metrics are bounded between zero and one, with an autoregressive model achieving a score of one on both.
Detailed definitions are provided in \Cref{sec:supp:arness}.

We measure AR-ness for long-form generation on CaptionQA, with one token committed per forward pass.
As shown in \Cref{tab:arness}, \ourmethod meaningfully affects neither local nor global AR-ness. The scores are overall significantly above the random baseline and on par with the results reported for AR-adapted diffusion models by Gong~\etal.

\subsection{Qualitative Examples}\label{sec:qualitative}

\Cref{fig:captions} shows two qualitative examples from the evaluation of the 8B \ourmethod model and the uniform masking baseline on CaptionQA, with the substantial differences between the captions highlighted.
Overall, \ourmethod produces more comprehensive captions, providing more details under the exact same prompt.
In the first example, which depicts an extremely cluttered scene, \ourmethod mentions significantly more objects and captures fine details, for example by describing the texture of the flooring and the table or by accurately referencing and distinguishing the two screwdrivers on the table in focus.
In the second example, which displays an economic chart, the uniform masking baseline gives a high-level overview of the type of information present without going into detail on the information itself.
In contrast, \ourmethod directly transcribes more of the high-level informative text from the image and goes into fine-grained detail on each bar of the chart.
These observations help explain the performance gains of \ourmethod on captioning datasets.

\section{Conclusion}\label{sec:conclusion}

In this work, we introduce \textbf{Fo}cused \textbf{Di}ffusion (\ourmethod), a novel framework for training masked diffusion multimodal models.
We propose to shift the masking probabilities of the individual tokens towards those that carry multimodally important information, as judged by a pretrained autoregressive teacher.
Our method is particularly well-suited to the common setting in which a diffusion model is converted from an existing autoregressive model, as the original model can then be used as the teacher.
We showcase \ourmethod by training state-of-the-art generalist diffusion VLMs at the 4B and 8B scales, where it consistently outperforms uniform masking on a variety of tasks, with particularly large improvements on captioning.
Additionally, we demonstrate the generalizability of our approach by fine-tuning both our model and the prior state of the art on scene graph generation, using a specialized teacher from a different model family.
In both settings, \ourmethod consistently produces better models than uniform masking, without requiring any changes to the model architecture or the inference procedure.

\section*{LLM Usage Statement}

Anthropic Claude Opus (5 and 5.5) and Fable (5.1 and 5.2) models were used for implementing parts of the experiments' codebase, supporting scripts, training runtime optimization, and bug fixing.
The Fable models were likewise used to refine all the figures in this paper from prototypes provided by the authors, as well as for minor grammar and fluency-related edits of the paper's text.

\section*{Acknowledgments}

This work was funded by the Federal Ministry of Research, Technology, and Space (BMFTR) under the project XEI, FKZ: 16IS24079A. 
The authors gratefully acknowledge the Gauss Centre for Supercomputing e.V. (www.gauss-centre.eu) for providing computing time on the JUPITER Booster at Jülich Supercomputing Centre (JSC) under the project token-compression, and the computing resources provided by the ML Cloud of the Tübingen AI Center.
We thank the International Max Planck Research School for Intelligent Systems (IMPRS-IS) for supporting Alexander Agroskin.
{
    \small
    \bibliographystyle{ieeenat_fullname}
    \bibliography{main}
}

\clearpage
\setcounter{page}{1}
\maketitlesupplementary

\appendix

\section{Model Architecture Details}

Details on the hyperparameters of the models trained for the experiments in \Cref{sec:setup} are provided in \Cref{tab:model_details}.
We closely follow the Molmo2~\cite{clark2026molmo2} architecture, from which we initialize our block diffusion models.
We use $L = 8$ as the block size for the Molmo2-based block diffusion models, with the block-autoregressive attention mask applied to the text tokens and a full bidirectional attention mask applied to the image tokens.

We use the original Molmo2 codebase\footnote{\url{https://github.com/allenai/molmo2}} for our training and evaluation, adding support for block diffusion and the additional evaluation datasets.
\begin{table}[!ht]
\centering
\resizebox{\columnwidth}{!}{
\newcommand{\both}[1]{\multicolumn{2}{c}{#1}}
\newcommand{\group}[1]{\multicolumn{3}{@{}l}{\textbf{#1}}}

\begin{tabular}{@{}l *{2}{w{c}{3.2cm}} @{}}
\toprule
 & 4B & 8B \\
\midrule
\group{Vision encoder} \\
Model & \both{SigLIP~2 So400m/14} \\
Parameters & \both{383M} \\
Layer cutoff & \both{25} \\
Width / MLP width & \both{1152 / 4304} \\
MLP activation & \both{GELU} \\
Attention heads & \both{16} \\
Crop resolution & \both{$378 \times 378$ } \\
Patch size & \both{14}\\
\addlinespace
\group{ViT--LLM projector} \\
Parameters & 57M & 88M \\
Pooling & \both{$2 \times 2$ patches, 16 heads} \\
Projector MLP width & 9728 & 12288 \\
Projector activation & \both{SwiGLU} \\
\addlinespace
\group{Language model} \\
Base LLM & Qwen3-4B & Qwen3-8B \\
Parameters & 4.02B & 8.19B \\
Layers & \both{36} \\
Width & 2560 & 4096 \\
MLP width & 9728 & 12288 \\
MLP activation & \both{SwiGLU} \\
Heads  & \both{32} \\
KV Heads & \both{8} \\
Head dimension & \both{128} \\
Normalization & \both{pre-norm RMSNorm, QK-norm} \\
RoPE $\theta$ & $5 \times 10^{6}$ & $10^{6}$ \\
Vocabulary & \both{152{,}064} \\
Tied embeddings & yes & no \\
Residual dropout & \both{0.1} \\
\addlinespace
\group{Input} \\
Image crops & \both{1 overview + up to 8 crops} \\
Crop overlap & \both{4 patches per side} \\
Max sequence length & \both{8192 tokens} \\
\addlinespace
\group{Block diffusion} \\
Block size & \both{8 tokens} \\
Text tokens attn. & \both{block-causal} \\
Image tokens attn. & \both{bidirectional} \\
\bottomrule
\end{tabular}
}
\caption{Architecture hyperparameters for the 4B and 8B setting of the generalist diffusion VLM experiments.}
\label{tab:model_details}
\end{table}

\section{Training Details}
\subsection{Training Hyperparameters}

The training hyperparameters of the generalist diffusion VLMs from \Cref{sec:setup} are provided in \Cref{tab:train_details}.
The 4B and 8B models share the same training configuration and differ only in the micro-batch size and in the teacher that provides the VIG scores.

We update only the language model, while the vision encoder and the vision-language connector remain frozen.
Within the language model, the input token embeddings are kept frozen as well.
The learning rate is warmed up linearly from zero to its peak value of $4 \times 10^{-5}$ over the first 100 steps and then follows cosine decay to 10\% of the peak value at the final step.
We clip the gradient norm at 1 and do not use weight decay.

Each model is trained for 1000 steps on four Nvidia GH200 GPUs with a global batch size of 256 packed sequences, with every device processing  micro-batches of eight and four sequences for the 4B and 8B models respectively and accumulating the gradients before each optimizer step.
We train in bfloat16 precision with automatic mixed precision and compute the loss on float32 logits.

The attention mask of block diffusion training is highly sparse, as a noised block attends only to itself and to the clean context that precedes it, and the samples packed into one sequence do not attend to each other.
Instead of materializing this mask as a dense additive bias, we express it as a FlexAttention~\cite{dong2025flexattention} block mask, which allows the compiled attention kernel to skip the fully masked regions of the attention matrix.
The attention pattern itself remains the one described in \Cref{sec:setup}.

The noise level $t$ is sampled from $\mathcal{N}\left(0.5, 0.1^2\right)$ and clamped to $[0.2, 0.7]$.
Under focused and uniform masking, each of the two noised copies of a sample draws its own noise level and its own mask, whereas under complementary masking the second copy receives the complement $\overline{M_{t}}$ of the first mask and is thus masked at the rate $1 - t$.
In addition to the $1/t$ weight of the diffusion loss, we retain the loss normalization of Molmo2~\cite{clark2026molmo2}, which scales the loss of a response by the inverse square root of its number of loss tokens and thereby keeps long responses such as detailed captions from dominating the training signal.
We likewise keep the auxiliary loss of the Molmo2 codebase, which penalizes the squared log-partition function $\log^2 Z$ of the output softmax with a weight of $10^{-4}$.
The uniform masking baselines use the same hyperparameters and apply uniform masking to all samples, including the text-only ones.

\begin{table}[!ht]
\small
\centering
\newcommand{\both}[1]{\multicolumn{2}{c}{#1}}
\newcommand{\group}[1]{\multicolumn{3}{@{}l}{\textbf{#1}}}
\resizebox{\columnwidth}{!}{
\begin{tabular}{@{}l *{2}{w{c}{3.2cm}} @{}}
\toprule
 & 4B & 8B \\
\midrule
\group{Optimization} \\
Trained parameters & \both{language model w/o input embeddings} \\
Optimizer & \both{AdamW} \\
$\beta_1$ / $\beta_2$ / $\epsilon$ & \both{0.9 / 0.95 / $10^{-6}$} \\
Weight decay & \both{0} \\
Peak learning rate & \both{$4 \times 10^{-5}$} \\
Learning rate schedule & \both{linear warmup, cosine decay} \\
Warmup steps & \both{100} \\
Final learning rate & \both{$4 \times 10^{-6}$} \\
Gradient clipping & \both{norm of 1} \\
Training steps & \both{1000} \\
Precision & \both{bfloat16 (automatic mixed precision)} \\
Sequence length & \both{8192 tokens, packed} \\
\addlinespace
\group{Masking} \\
Noised copies & \both{2} \\
Noise level $t$ & \both{$\mathcal{N}(0.5, 0.1^2)$, clamped to $[0.2, 0.7]$} \\
Focused masking \% & \both{75\% of the batch} \\
Comp. masking \% & \both{25\% of the batch} \\
Amplifier $\lambda$ & \both{1} \\
Multiplier floor $m_{\min}$ & \both{0.1} \\
VIG teacher & Molmo2-4B & Molmo2-8B \\
\bottomrule
\end{tabular}
}
\caption{Training hyperparameters for the 4B and 8B setting of the generalist diffusion VLM experiments. The masking rows describe \ourmethod, while the uniform masking baselines mask all samples uniformly.}
\label{tab:train_details}
\end{table}

\subsection{Dataset Mixture}\label{sec:supp:data}

\Cref{tab:data_mixture} lists the datasets of the training mixture from \Cref{sec:setup} together with their sizes and sampling probabilities.
We follow the sampling scheme of Molmo2~\cite{clark2026molmo2}: the datasets are divided into groups, and each group $g$ is assigned a fixed share $w_g$ of the training samples.
Within its group, a dataset $d$ with $N_d$ training samples and a dataset-specific rate $r_d$ is sampled to fill a batch with a probability proportional to $r_d \sqrt{N_d}$, resulting in the overall sampling probability
\begin{equation}
  p_d = w_g \cdot \frac{r_d \sqrt{N_d}}{\sum_{d' \in g} r_{d'} \sqrt{N_{d'}}}.
\end{equation}
The square root downsamples the large datasets relative to their size, which prevents them from dominating the mixture, while the rates $r_d$ allow for manual control over the balance within a group.
We use three groups: captioning and dialogue data with half of the training samples, visual question answering data with 40\%, and text-only data with the remaining 10\%.

\begin{table}[!ht]
\small
\centering
\newcommand{\group}[1]{\multicolumn{4}{@{}l}{\textbf{#1}}}
\resizebox{\columnwidth}{!}{%
\begin{tabular}{@{}lccc@{}}
\toprule
\textbf{Dataset} & \textbf{\# Samples} $N_d$ & \textbf{Rate} $r_d$ & \textbf{\begin{tabular}[c]{@{}c@{}}Sampling\\ Prob. (\%)\end{tabular}} \\ \midrule
\group{Captioning and dialogue ($w_g = 50\%$)} \\
PixMo-Cap~\cite{deitke2025molmo} & 604{,}751 & 12 & 25.26 \\
PixMo-CapQA~\cite{deitke2025molmo} & 159{,}735 & 17 & 18.39 \\
PixMo-AskModelAnything~\cite{deitke2025molmo} & 45{,}418 & 11 & 6.35 \\
\addlinespace
\group{Visual question answering ($w_g = 40\%$)} \\
A-OKVQA~\cite{schwenk2022aokvqa} & 16{,}540 & 2 & 1.91 \\
OK-VQA~\cite{marino2019ok} & 9{,}009 & 1.5 & 1.06 \\
AI2D~\cite{kembhavi2016ai2diagram} & 15{,}042 & 2 & 1.83 \\
TextVQA~\cite{textvqa} & 34{,}602 & 2 & 2.77 \\
CoSyn (documents)~\cite{yang2025scalingcosyn} & 71{,}282 & 4 & 7.95 \\
LLaVA-665K~\cite{liu2023visual} & 51{,}307 & 4.5 & 7.59 \\
CoSyn (charts)~\cite{yang2025scalingcosyn} & 116{,}814 & 4 & 10.18 \\
ChartQA~\cite{masry2022chartqa} & 28{,}299 & 3 & 3.76 \\
DocVQA~\cite{mathew2021docvqa} & 39{,}463 & 2 & 2.96 \\
\addlinespace
\group{Text-only ($w_g = 10\%$)} \\
Tülu 3~\cite{lambert2024tulu} & 982{,}467 & 1 & 10.00 \\ \bottomrule
\end{tabular}%
}
\caption{The training mixture of the generalist diffusion VLMs. Every group receives a fixed share $w_g$ of the training samples, which is distributed among its datasets proportionally to $r_d \sqrt{N_d}$. The rates $r_d$ are relative within a group.}
\label{tab:data_mixture}
\end{table}

\subsection{Scene Graph Training}\label{sec:supp:sgg}

The scene graph models in \Cref{tab:sggsft} are fine-tuned with the optimizer, the learning rate schedule, the batch size, the precision, and the noise level sampling from \Cref{tab:train_details}.

We train on the combined training splits of PSG~\cite{yang2022panoptic} and VG150~\cite{krishna2017visual} for two epochs.
The target scene graph is a single JSON object that starts with the number of objects, followed by the list of objects, each with an identifier of the form \texttt{label.number} and a bounding box in the XYXY format with coordinates scaled to $[0, 1000]$, and by the list of subject-predicate-object triples over these identifiers.
Stating the number of objects first lets the model commit to the length of the object list before generating it.

Visual Genome frequently annotates the same region multiple times, which we found to encourage a model trained on these annotations to repeat objects during generation.
We therefore filter the overlapping bounding boxes in the training graphs: a box is removed if its IoU with a previously kept box of the same category is at least 0.9, in which case its relations are reassigned to the kept box, and the relations that thereby become duplicates or self-relations are dropped.
The evaluation splits are left unchanged.

The VIG scores of the scene graph tokens are computed in the same way as for the generalist models, with R1-SGG 2B~\cite{r1sgg} scoring every token of the target scene graph under the original and under the blurred image.
SDAR-VL is fine-tuned from the released SDAR-VL-Instruct 4B checkpoint within the same training framework, on the same data and with the same VIG scores as our model.
We keep its native block size of 4 together with its own prompt format and image preprocessing, and limit its image grid to at most six tiles so that every image fits into the 8192-token sequence.

\section{Evaluation Details}\label{sec:supp:eval}

\subsection{LLM-as-a-Judge Setup}\label{sec:supp:judge}

Three of the benchmarks in \Cref{tab:mainresults} are scored by an LLM judge: CharXiv~\cite{wang2024charxiv}, CaptionQA~\cite{yang2026captionqa}, and CAPabilityBench~\cite{liu2026capability}.
For all of them, we follow the official evaluation protocols and use DeepSeek-v4.1-Flash-1017~\cite{xu2026deepseek} as the judge, queried at a temperature of 0.
In all three protocols the judge is language-only: it receives the response of the evaluated model, but not the image.
The same judge and prompts are used for every evaluated model, including the baselines evaluated by us.

\paragraph{CaptionQA}
CaptionQA measures how well a caption can replace the image it describes.
The evaluated model first generates a caption for each of the 657 benchmark images, and the judge then answers the multiple-choice questions of the image from the caption alone, one question per call.
Following the official protocol, the option ``Cannot answer from the caption'' is appended to every question that is not a yes/no question, and the options are shuffled with the fixed random seed of the official implementation.
The exact prompt is shown in \Cref{fig:captionqa_prompt}.
The reply of the judge is limited to 4 tokens, from which the answer letter is extracted.
A question is scored with $1$ if the judge selects the correct option, with $1/K + 0.05$ if it selects ``Cannot answer from the caption'', where $K$ is the number of original options, and with $0$ otherwise.
The CaptionQA score in \Cref{tab:mainresults} averages these per-question scores.

\begin{figure}[!ht]
\small
\fbox{\parbox{\dimexpr\columnwidth-2\fboxsep-2\fboxrule\relax}{\raggedright
\textbf{System prompt}\\[0.2em]
\texttt{You are given a caption describing an image, and a question about the image. Answer with a SINGLE LETTER (A, B, C, ...), no explanation.}\\[0.8em]
\textbf{User prompt}\\[0.2em]
\texttt{Caption:}\\
$\langle$\textit{generated caption}$\rangle$\\[0.6em]
\texttt{Question:}\\
$\langle$\textit{question}$\rangle$\\[0.6em]
\texttt{Options:}\\
\texttt{A.} $\langle$\textit{first option}$\rangle$\\
\texttt{B.} $\langle$\textit{second option}$\rangle$\\
\texttt{...}\\[0.6em]
\texttt{Answer:}
}}
\caption{The judge prompt of the CaptionQA evaluation. The placeholders in angle brackets are filled with the caption of the evaluated model and with the question and its shuffled options.}
\label{fig:captionqa_prompt}
\end{figure}

\paragraph{CharXiv}
We evaluate on the validation split of CharXiv, as the answers of the test split are withheld.
For every question, the judge receives the ground truth answer together with the response of the evaluated model, extracts the final answer from the response, and assigns a binary score.
We use the official grading prompts of the descriptive and the reasoning questions without modification, including their rubrics and in-context examples.
Our setup deviates from the official implementation by replacing GPT-4o as a judge, and grading the responses to the descriptive questions one at a time instead of in batches of five.

\paragraph{CAPabilityBench}
CAPabilityBench annotates every image with a single fact from one of nine views: object category, object number, object color, spatial relation, scene, camera angle, OCR, style, and character identification.
We evaluate on these image views and leave out the video views of the benchmark.
The evaluated model describes the image following the official captioning prompt, and the judge decides whether the caption states the annotated fact correctly, states it incorrectly, or does not mention it.
For every view, the precision is the fraction of correct captions among those that mention the fact, the recall is the fraction of correct captions among all captions, and the F1 score is their harmonic mean.
The score in \Cref{tab:mainresults} is the mean F1 score of the nine views.
We use the official judge prompts of every view without modification.
We replace the GPT-4-Turbo used in the original implementation with our judge.

\subsection{AR-Ness}\label{sec:supp:arness}

Gong~\etal~\cite{gong2026diffucoder} define the local and the global AR-ness with a window size $k$.
We report both metrics for $k = 1$ and state their definitions for this case and for the setting of our evaluation, in which exactly one token is committed per forward pass.
Committing one token per forward pass yields a total order over the positions of a response.
Let the response consist of $N$ tokens at the positions $1, \dots, N$, and let $\pi_s$ denote the position that is unmasked at the decoding step $s$, so that $\left(\pi_1, \dots, \pi_N\right)$ is a permutation of the positions.

\emph{Local AR-ness} is the fraction of decoding steps that unmask the position immediately following the one unmasked at the previous step:
\begin{equation}
  \mathrm{AR}_{\text{local}} = \frac{1}{N} \sum_{s=1}^{N} \mathbf{1}\left[\pi_s = \pi_{s-1} + 1\right],
\end{equation}
where we set $\pi_0 = 0$, so that the first step counts if it continues the prompt.
\emph{Global AR-ness} is the fraction of decoding steps that unmask the leftmost position that is still masked:
\begin{equation}
  \mathrm{AR}_{\text{global}} = \frac{1}{N} \sum_{s=1}^{N} \mathbf{1}\left[\pi_s = \min_{s' \geq s} \pi_{s'}\right].
\end{equation}
Both metrics are computed per response and averaged over all responses, which in \Cref{tab:arness} are the captions generated for the CaptionQA images.
Left-to-right decoding attains a value of one on both.
A response ends with its first \texttt{[EoS]} token, so the \texttt{[EoS]} tokens that pad the last block and the decoding steps that unmask them are not counted.

As block diffusion decodes the blocks one after another, even a model that unmasks the positions within a block in a uniformly random order obtains non-zero scores.
For such a model, a step that is not the first one of its block continues the previous position with probability $1/L$ and the first step of a block with probability $1/L^2$, while a step with $n$ masked positions left in the block selects the leftmost one with probability $1/n$.
For long responses, the expected scores of this random unmasking order therefore are
\begin{equation}
  \mathbb{E}\left[\mathrm{AR}_{\text{local}}\right] = \frac{L^2 - L + 1}{L^3},
\end{equation}
\begin{equation}
  \mathbb{E}\left[\mathrm{AR}_{\text{global}}\right] = \frac{1}{L} \sum_{n=1}^{L} \frac{1}{n},
\end{equation}
which approximately equals $0.111$ and $0.340$ for our block size of $L = 8$ and corresponds to the first row of \Cref{tab:arness}.

\subsection{Amplification Ablations}\label{sec:supp:lambda}

\begin{table*}[ht!]
\centering
\resizebox{\textwidth}{!}{%
\begin{tabular}{@{}lcccccccccc|ccc@{}}
\toprule
\textbf{Model} & \textbf{$\lambda$} & \textbf{AI2D} & \textbf{\begin{tabular}[c]{@{}c@{}}CharXiv \\ (Description)\end{tabular}} & \textbf{\begin{tabular}[c]{@{}c@{}}CharXiv \\ (Reasoning)\end{tabular}} & \textbf{RWQA} & \textbf{MMMU} & \textbf{CVBench} & \textbf{BLINK} & \textbf{\begin{tabular}[c]{@{}c@{}}CaptionQA \\ (score)\end{tabular}} & \textbf{\begin{tabular}[c]{@{}c@{}}CAPability \\ (F1)\end{tabular}} & \textbf{VQA Score} & \textbf{Captions Score} & \textbf{All Avg.} \\ \midrule
Uniform 4B & - & \textbf{84.7} & 60.7 & 39.5 & \textbf{76.3} & 49.8 & 80.2 & 63.2 & 75.6 & 60.8 & 64.9 & 68.2 & 65.6 \\
\multirow{5}{*}{\ourmethod 4B} & 1 & \textbf{84.7} & \textbf{66.5} & 42.1 & 76.1 & \textbf{50.8} & 81.1 & 63.8 & 80.5 & 64.1 & \textbf{66.4} & 72.3 & \textbf{67.7} \\
 & 2 & 84.2 & 65.2 & \textbf{42.8} & 75.6 & 50.1 & 81.9 & 63.6 & 80.9 & 64.5 & 66.2 & 72.7 & 67.6 \\
 & 3 & \textbf{84.7} & 64.8 & 42.2 & 75.7 & 50.3 & 81.8 & \textbf{64.1} & 81.4 & 64.1 & 66.2 & 72.8 & \textbf{67.7} \\
 & 4 & 83.4 & 63.2 & 42.7 & 74.9 & 49.7 & \textbf{82.3} & \textbf{64.1} & \textbf{82.1} & \textbf{64.8} & 65.8 & \textbf{73.5} & 67.5 \\
 & 5 & 82.1 & 61.8 & 41.3 & 73.2 & 49.1 & 81.0 & 63.3 & 81.4 & 62.1 & 64.5 & 71.8 & 66.1 \\ \bottomrule
\end{tabular}%
}
\caption{Per-benchmark results of the ablation study on the amplifier $\lambda$ at the 4B scale. The VQA and the captions scores average the first seven and the last two benchmarks respectively. Best results are \textbf{bolded}.}
\label{tab:amp_sweep_full}
\end{table*}

\Cref{tab:amp_sweep_full} extends the ablation of the amplifier $\lambda$ in \Cref{tab:amp_sweep} to the individual benchmarks.
All models are trained at the 4B scale in the setting described in \Cref{sec:setup} and differ only in $\lambda$.
The individual benchmarks fall into three groups according to their response to the amplification.

The first group does not benefit from focused masking at all.
On AI2D and RWQA, the scores stay within 0.7 points of the uniform masking baseline up to $\lambda = 3$ and fall more than one point below it from $\lambda = 4$ onward.

The second group gains the most from focused masking at $\lambda = 1$ and then slowly degrades as the amplification increases.
CharXiv (Description) improves by 5.8 points over uniform masking at $\lambda = 1$ and gradually loses most of this gain afterwards, although it remains above the baseline for every amplifier.
MMMU follows the same pattern on a smaller scale, with a gain of 1.0 points at $\lambda = 1$ that vanishes at $\lambda = 4$.

The third group benefits from further amplification.
Instead of degrading, CharXiv (Reasoning), CVBench, BLINK, and both captioning benchmarks tend to improve further as $\lambda$ grows and attain their best scores, or scores within 0.1 points of them, at $\lambda = 4$.
The effect is the most pronounced on CaptionQA, which improves monotonically from 80.5 at $\lambda = 1$ to 82.1 at $\lambda = 4$, and on CVBench, which gains another 1.2 points over $\lambda = 1$.

At $\lambda = 5$, the performance drops on every benchmark compared to $\lambda = 4$, by 0.6 to 2.7 points.
As noted in \Cref{sec:experiments}, this corresponds to the point where the tokens with high VIG scores are masked with a probability close to one.

Overall, these trends imply that focused masking provides gains in general, with the average over all benchmarks exceeding that of uniform masking for every tested amplifier, while $\lambda$ can be adjusted if a specific task is targeted.
A moderate amplifier of $\lambda = 1$, which we use for our main models, yields the best VQA score, whereas a larger amplifier of up to $\lambda = 4$ is preferable for captioning.

\section{Additional Analyses}
\subsection{VIG Score Distribution}

\begin{figure}
    \centering
    \includegraphics[width=\linewidth]{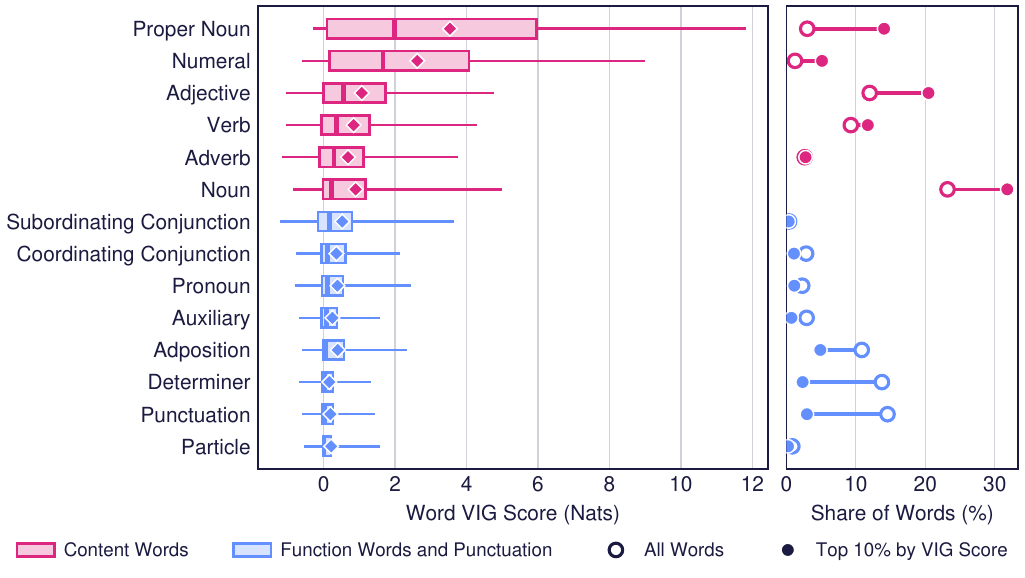}
    \caption{VIG scores by part of speech, computed with the Molmo2-4B teacher on 50K captions sampled from PixMo-Cap~\cite{deitke2025molmo}, where the score of a word is the sum of the scores of its tokens.
Left: the distribution of the word scores, with the box spanning the interquartile range, the thick line marking the median, the whiskers reaching from the 5th to the 95th percentile, and the diamond marking the mean.
Right: the share of each part of speech among all words (rings) and among the 10\% of words with the highest scores (discs).}\label{fig:vigpos}
\end{figure}

\begin{figure*}
    \centering
    \resizebox{0.97\textwidth}{!}{
    \includegraphics{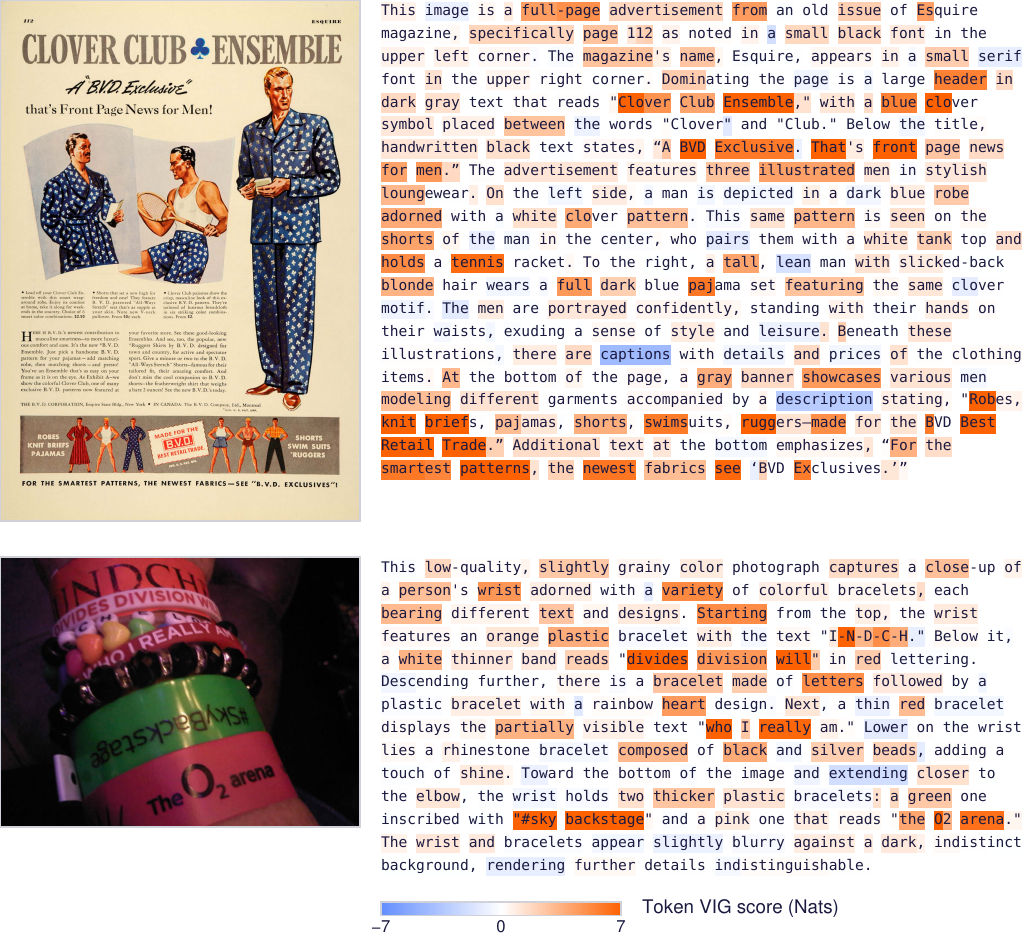}
    }
    \caption{Per-token VIG scores of the Molmo2-4B teacher for two PixMo-Cap~\cite{deitke2025molmo} training captions.
Tokens are colored orange where the original image makes them more predictable than the blurred one and blue where it makes them less predictable, and are left white where the image makes no difference.
The highest scores fall on the tokens that name objects, their attributes, and the text visible in the image, whereas function words and punctuation stay close to zero.}
    \label{fig:vigqual}
\end{figure*}

To better understand which tokens are prioritized by focused masking, we analyze the VIG scores from \Cref{sec:meth_vig} that the Molmo2-4B teacher assigns to the captions of PixMo-Cap.
\Cref{fig:vigpos} relates the scores to the parts of speech.
As expected, the content words, namely proper nouns, numerals, adjectives, verbs, adverbs, and nouns, obtain higher scores than the function words and the punctuation, whose scores are concentrated around zero.
Proper nouns and numerals stand out by a wide margin, which is plausible, as names, transcribed text, and quantities can rarely be inferred from the language context alone.
For every part of speech, the mean score lies above the median, that is, most words receive low scores, and the visual information is concentrated in a minority of the words, further supporting the original motivation of sparse multimodal information in the training samples.
The content words make up roughly half of all words, but the majority of the 10\% of words with the highest scores, while determiners and punctuation, which together account for more than a quarter of all words, are reduced to a small fraction of this subset.

\Cref{fig:vigqual} shows the scores of the individual tokens for two training captions.
The tokens related to the objects in the image receive positive scores: these are the names of the objects, such as ``robe'', ``tennis'' or ``wrist'', and their attributes, such as the colors ``blue'', ``orange'' or ``green''.
The highest scores are assigned to the text transcribed from the image, such as ``Clover Club Ensemble'' in the first and ``the O2 arena'' in the second example, since such text cannot be predicted without reading it from the image.

The examples also reveal a limitation of scoring individual tokens with an autoregressive teacher.
When a word is split into several tokens, a high score is typically assigned only to its first token, as for ``Esquire'', ``loungewear'', ``pajama'' or ``swimsuits'' in the first example.
Once the first token of a word is given, the remaining ones can mostly be completed from the language context, so their scores stay close to zero and focused masking raises the masking probability of the first token only.
We expect the effect of this limitation to be small, as the first token often is the most meaningful part of the word, such as ``lounge'' in ``loungewear'' or ``swim'' in ``swimsuits'', and many common words are represented by a single token.
We leave focused masking at the level of entire words to future work.

\subsection{Additional Qualitative Examples}

\Cref{fig:supp_captions} complements the qualitative comparison in \Cref{sec:qualitative} with further examples from the CaptionQA evaluation, this time at the 4B scale.
As in \Cref{fig:captions}, the captions of \ourmethod and of the uniform masking baseline are generated for the same image under the same prompt, and the substantial differences between them are highlighted.
The examples show the same trend as at the 8B scale, with \ourmethod providing more concrete details than the uniform masking baseline.
This observation is consistent with the higher scores of the 4B \ourmethod model on the captioning benchmarks in \Cref{tab:mainresults}.

\begin{figure*}[!htp]
  \centering
  \resizebox{\textwidth}{!}{\input{fig/supp_fig_caption_comparison}}
  \caption{Additional qualitative comparison of CaptionQA captions produced by uniform masking and \ourmethod at the 4B scale, with the substantial differences related to certain image parts highlighted by the respective colour.}\label{fig:supp_captions}
\end{figure*}

\end{document}